\documentclass[10pt,twocolumn,letterpaper]{article}

\usepackage{cvpr}

\usepackage{cuted}        
\usepackage{caption}
\usepackage{graphicx}
\usepackage{amsmath,amssymb}
\usepackage{booktabs}
\usepackage{multirow}
\usepackage{xcolor}
\usepackage{colortbl}
\definecolor{oursbg}{HTML}{E4F4F3}  
\usepackage{xspace}
\usepackage{microtype}

\newcommand{\method}{LEGate\xspace}
\newcommand{\bench}{MedAbsent\xspace}
\newcommand{\msam}{Medical-SAM3\xspace}
\newcommand{\bp}{BiomedParse\xspace}
\newcommand{\best}[1]{\textbf{#1}}

\DeclareMathOperator{\LSE}{LSE}
\newcommand{\fitwidth}[1]{\resizebox{\ifdim\width>\linewidth\linewidth\else\width\fi}{!}{#1}}

\usepackage{float}
\usepackage{algorithm}
\usepackage[noend]{algpseudocode}
\usepackage{enumitem}
\setlist[itemize]{leftmargin=1.1em,itemsep=1pt,topsep=2pt,parsep=0pt}

\definecolor{cvprblue}{rgb}{0.21,0.49,0.74}
\usepackage[breaklinks,colorlinks,allcolors=cvprblue]{hyperref}

\title{Segmenting What Isn't There: Local Evidence Gating\\for Absent-Target Hallucination in Medical Segmentation}

\author{Tina Khezresmaeilzadeh$^{1}$\quad Sajjad Ghiasvand$^{2}$\quad Ardalan Aryashad$^{1}$\\[2pt]
Parsa Razmara$^{1}$\quad Seyedarmin Azizi$^{1}$\\[4pt]
{\normalsize $^{1}$University of Southern California, USA\qquad $^{2}$UC Santa Barbara, USA}}

\hypersetup{pdftitle={Segmenting What Isn't There: Local Evidence Gating for Absent-Target Hallucination in Medical Segmentation},pdfauthor={Tina Khezresmaeilzadeh, Sajjad Ghiasvand, Ardalan Aryashad, Parsa Razmara, Seyedarmin Azizi}}

\begin{document}
\maketitle
\begin{strip}
\centering
\vspace{-1.2em}
\includegraphics[width=\linewidth]{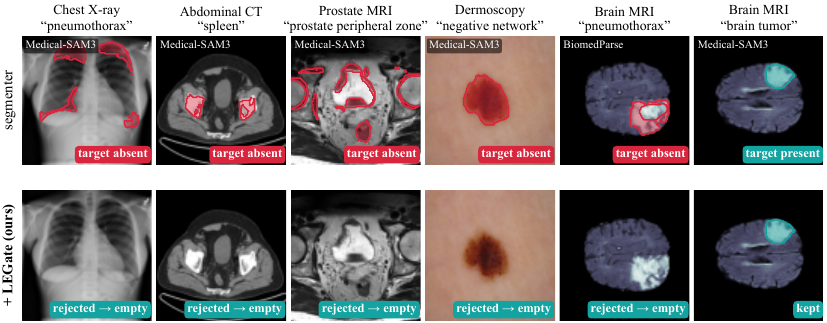}
\captionsetup{hypcap=false}
\captionof{figure}{\textbf{Text-prompted medical segmenters hallucinate absent findings.}
Top: real test cases from our benchmark. Asked for a target that is absent from the image, \msam~\cite{jiang2026medicalsam3} segments a pneumothorax at both lung apices, a ``spleen'' on a pelvic slice, the bladder and femoral heads for an absent prostate zone, and a dermoscopic pattern on a lesion that does not have it. \bp~\cite{zhao2025biomedparse} returns the brain tumor when asked for \emph{pneumothorax}. Bottom: \method, a presence gate trained once on 11 datasets, removes these masks and keeps the real tumor (right).}
\captionsetup{hypcap=true}
\label{fig:teaser}
\end{strip}
\begin{abstract}
Text-prompted medical segmenters return a mask for a named target, but they are evaluated only on targets that are present. In clinical use, such as querying every finding on a report template, many requested targets are absent, and any returned mask is a false finding. We study whether these segmenters recognize absent targets. We introduce \bench, a benchmark built from 11 public datasets in 7 imaging modalities, with four categories of absent prompt: an absent finding, a similar-looking finding, the correct finding on the wrong side, and a target from another modality. All four segmenters we evaluate, from four model families, produce a mask for 32--90\% of absent findings, and their built-in presence mechanisms do not prevent this. Whole-image presence scores distinguish scan types well but are much weaker at detecting whether a finding is present. We propose \method, a gate that needs no access to the segmenter's weights or features: it keeps a mask only if the patch-level evidence for the target exceeds a threshold predicted from the prompt alone. Trained once, \method reduces absent-finding hallucination by 3.3--4.8$\times$ on all four segmenters (mean over datasets) at a mean cost of 0.1--1.3 Dice points, and achieves lower absent-finding hallucination than every baseline we evaluated, including the same encoder with a whole-image threshold. On three external datasets, it reduces wrong-modality hallucination to 4.6\%, compared with 65.1\% for the segmenter's own presence check, while same-modality absent findings at new sites remain harder.
\end{abstract}
\section{Introduction}
\label{sec:intro}

Machine learning has become an important tool for clinical risk prediction~\cite{rajkomar2018scalable,jin2026postoperative,sanjaya2026temporal} and automated medical image analysis~\cite{esteva2017dermatologist,razmara2024fever}. Advances in representation learning and multimodal modeling have further extended these capabilities to diverse biomedical data, including medical images and neural recordings~\cite{azizeddin2026multimodal,azizeddin2026eeg,moor2023foundation,schneider2023learnable}. A \emph{text-prompted segmenter} takes an image and a short text that names a target, such as ``liver tumor'', and returns a mask of that target. Recent models cover many modalities~\cite{ma2024medsam,zhao2023sat,zhao2025biomedparse,jiang2026medicalsam3} and can be used to query every finding on a report template or triage list. In such use, many requested targets are absent, and the only correct output is an empty mask; any returned mask is a false finding that downstream steps may pass on. Standard medical segmentation benchmarks, however, evaluate only targets that are present, so the behavior of these segmenters on absent targets is largely unexplored.

This problem has been studied for natural images. Vision--language models describe objects that are not in the image~\cite{rohrbach2018chair,li2023pope}, and referring segmentation now includes expressions that match no object~\cite{liu2023gres,hu2023refzom}. In medicine, it has been raised for segmenters built on multimodal language models~\cite{choi2026mimicils,tong2026medveriseg}. We ask the same question for text-prompted medical segmenters: does a segmenter recognize when the named target is absent? A segmenter \emph{hallucinates} when the prompted target is absent but the returned mask covers at least 0.5\% of the image; we call this failure \emph{absent-target hallucination}.

To answer this question, we build \bench from 11 public datasets in 7 modalities, with fixed splits and four categories of absent prompt: absent finding, look-alike, wrong side and wrong modality (\cref{sec:problem}). Absent findings and look-alikes are posed on the same type of scan as present findings, so recognizing the scan type is not sufficient. Related failures arise when models rely on contextual cues rather than direct evidence, both in visual recognition~\cite{singh2020context,razmara2026diagnosing} and agent decision-making~\cite{khezresmaeilzadeh2026claim}. All four segmenters we evaluate, \msam~\cite{jiang2026medicalsam3}, \bp~\cite{zhao2025biomedparse}, CLIPSeg~\cite{luddecke2022clipseg} and MedCLIP-SAMv2~\cite{koleilat2024medclipsamv2}, from four model families, produce a mask for 69.3\%, 32.2\%, 62.1\% and 89.6\% of absent findings (\cref{fig:teaser,tab:segmenters}), and their built-in presence mechanisms, including the presence token inherited from SAM~3~\cite{carion2025sam3}, do not prevent this. Whole-image presence scores mainly identify the scan type: a classifier trained with our data on the global BiomedCLIP image embedding~\cite{zhang2025biomedclip} separates real findings from wrong-modality prompts with an AUROC of 98.3, but from absent findings with only 84.2.

We propose \method (Local-Evidence Gate), a separate presence gate. It decouples \emph{whether} the target is present from \emph{where} it is: the segmenter predicts where, and \method decides whether to keep the mask or return an empty one. \method builds on a text-steerable vision encoder~\cite{ruthardt2026steervit}, in which the prompt enters every image block through cross-attention, so each patch feature depends on the prompt. It pools the evidence for the prompt over the patches and compares it with a threshold predicted from the prompt alone, so the threshold cannot drop merely because the scan is of the expected type. Trained once on 11 datasets with all four categories of absent prompt as negatives, it never accesses the segmenter's weights, features or masks, so one gate serves every segmenter, including those without a presence mechanism. Across all four segmenters, \method reduces absent-finding hallucination by 3.3--4.8$\times$ (mean over datasets and three training runs) at a mean cost of 0.1--1.3 Dice points. It achieves lower absent-finding hallucination than every baseline gate we evaluated, including \emph{global-feature abstention}, which uses the same encoder with a threshold predicted from the whole image, and its scores are more comparable across prompts, so a single shared threshold suits them better.

Our contributions are:
\begin{itemize}
\item \textbf{\bench}, built from 11 public datasets: fixed splits, 7{,}580 test prompts labeled as present or as one of four categories of absent prompt, and left/right pairs (\cref{sec:problem}).
\item \textbf{An analysis} showing that all four segmenters hallucinate on 32--90\% of absent findings, and that whole-image presence scores distinguish scan types much better than they detect whether a finding is present (\cref{sec:main,sec:why}).
\item \textbf{\method}, a presence gate trained once for any text-prompted segmenter, with the lowest absent-finding hallucination of all gates on four segmenters and three training runs (\cref{sec:main,sec:why,sec:ablation,sec:external}).
\end{itemize}
\section{Related Work}
\label{sec:related}

\paragraph{Text-prompted medical segmentation.}
SAM~\cite{kirillov2023sam} and its medical versions~\cite{ma2024medsam} segment from boxes or points, which assume that the target exists. A text prompt, in contrast, can name a target that is absent. CLIPSeg~\cite{luddecke2022clipseg} segments from free text and is a common baseline in medical vision--language segmentation. SAT~\cite{zhao2023sat} and \bp~\cite{zhao2025biomedparse} segment many anatomical and pathological targets from their names, \msam~\cite{jiang2026medicalsam3} fine-tunes SAM~3~\cite{carion2025sam3} on medical data, and MedCLIP-SAMv2~\cite{koleilat2024medclipsamv2} turns the saliency map of a medical CLIP model into a box prompt for SAM. These models are evaluated on prompts whose target is present. \bp adds a statistical existence test, SAM~3 has a presence token, and a recent benchmark~\cite{liu2026benchmarking} reports very low image-level specificity for MedSAM3~\cite{liu2025medsam3}, a different medical version of SAM~3 from \msam. We evaluate such mechanisms on four clinically motivated categories of absent prompt.

\paragraph{Hallucination and empty targets.}
Object hallucination is well studied for captioning and visual question answering~\cite{rohrbach2018chair,li2023pope}. Referring segmentation benchmarks now include expressions that match no object~\cite{liu2023gres,hu2023refzom}. The intended object can also be absent from an augmented view~\cite{razmara2026safettaselectiveagreementawarefusion} or a video frame, where ReSight explicitly allows the tracker to mark its target as absent~\cite{aryashad2026resightagentictrackingreferring}. In medicine, MIMIC-ILS~\cite{choi2026mimicils} includes chest X-ray instructions whose lesion is absent, for segmenters built on multimodal language models~\cite{lai2024lisa}. The closest work to ours is MedVeriSeg~\cite{tong2026medveriseg}, a training-free verifier for such segmenters that scores the response map and routes ambiguous cases to vision-language agents; it is not evaluated on promptable segmenters such as \msam or on external data.

\paragraph{Presence prediction and abstention.}
\emph{Abstention} means that a model declines to answer, as in selective prediction~\cite{geifman2017selective} and out-of-distribution detection~\cite{hendrycks2017baseline}. Reliable rejection behavior remains a challenge across AI systems, including safety-aligned language models~\cite{ouyang2022training,potraghloo2026safestart} and clinical decision-support models, where LLMs face a trade-off between endorsing treatments despite evidence of resistance~\cite{ashrafi2026mutation} and rejecting partially supported options~\cite{ashrafi2026openmtb}. Detectors use a ``no object'' class~\cite{carion2020detr}, and no-target heads~\cite{liu2023gres} and presence tokens~\cite{carion2025sam3} play the same role in segmenters. These heads are trained inside one segmenter, need its weights, and cannot be added to pipelines without a presence output, such as MedCLIP-SAMv2. We decide presence outside the segmenter, so one gate serves segmenters without available weights or a presence head. Azizi \etal~\cite{azizi2026pointing} train a text-steerable encoder to refuse socially biased prompts, which corrects the encoder's own output. We instead use such an encoder as a separate judge for \emph{other} models, trained with clinical negatives including side-specific targets.

\paragraph{Weakly supervised localization and anomaly detection.}
Pooling patch scores into an image score with log-sum-exp (a smooth maximum) or top-$k$ pooling is common in weakly supervised localization~\cite{pinheiro2015image,durand2017wildcat}, including for chest X-ray findings~\cite{wang2017chestxray8}, and in multiple-instance learning~\cite{ilse2018attention}. Zero-shot anomaly detectors compare patch features with text about normal and abnormal states~\cite{jeong2023winclip,zhou2024anomalyclip}. \method also pools patch evidence with log-sum-exp, but its patch features are conditioned on the prompt inside the encoder, so the same image gives different evidence for different targets, and the pooled evidence is compared with a threshold predicted for each prompt.
\section{The \bench Benchmark}
\label{sec:problem}

\paragraph{Task and metrics.}
An instance consists of an image $x$, a prompt $t$ that names a target, and a label: \emph{present}, with a ground-truth mask, or one of four categories of absent prompt that differ in difficulty: an \textbf{absent finding} names a target that is not in the image (``retinal edema'' on a healthy retina); a \textbf{look-alike} names a finding similar to one that is present (``lung mass'' on a chest X-ray with a nodule); a \textbf{wrong-side} prompt names a finding that is on the other side (``left pleural effusion'' when the effusion is on the right); a \textbf{wrong-modality} prompt names a target of another modality or of a body region outside the image (``pneumothorax'' on a brain MRI). \emph{Absent prompt} refers to all four categories, \emph{absent finding} to the first. A method returns a mask $\hat M$. On absent instances we report the \textbf{hallucination rate}, the fraction of instances whose mask covers at least 0.5\% of the image, separately for each absent category. On present instances we report the \textbf{Dice} score with the ground-truth mask; a real finding whose mask is removed counts as Dice 0, so a gate that discards real findings loses Dice. All masks are compared at $128{\times}128$ pixels.

\paragraph{Operating point.}
We evaluate \emph{gates}: a gate computes a presence score $\pi(x,t)$, keeps the segmenter's mask when $\pi(x,t)\geq\tau$ and returns an empty mask otherwise (\cref{eq:gate}). A gate can reach zero hallucination by rejecting every prompt, so we compare gates at a fixed rate of kept real findings. Let $R_d(\tau)$ be the fraction of present instances of dataset $d$ in a held-out \emph{calibration} split with $\pi\geq\tau$. The \emph{operating threshold} $\tau$ is the largest value with $\frac{1}{D}\sum_{d=1}^{D}R_d(\tau)\geq0.95$ over the $D$ datasets, \ie the gate keeps 95\% of real calibration findings with equal weight per dataset (the \emph{operating point}). $\tau$ is set after training and is not used in it. We use one $\tau$ for all prompts and datasets, because a gate that handles a list of findings across scan types cannot be tuned for every prompt and site. The 95\% is an average: a dataset whose real findings score lower keeps fewer of them and loses more Dice. Separately from $\tau$, the threshold that turns each segmenter's response map into a mask is chosen on the calibration split to maximize Dice.

\begin{table}[t]
\centering
\footnotesize
\setlength{\tabcolsep}{1.8pt}
\caption{\textbf{\bench.} Eleven public datasets, split by patient where IDs exist (60\% train, 10\% calibration, 30\% test). Absent prompts are built from each image's own annotation.}
\label{tab:bench}
\fitwidth{%
\begin{tabular}{@{}llccc@{}}
\toprule
Dataset & Modality & Targets & Test img. & Absent prompts \\
\midrule
ChestX-Det~\cite{lian2021chestxdet} & X-ray & 13 & 400 & A, L, W, M \\
BraTS (MVFA)~\cite{baid2021brats,huang2024mvfa} & brain MRI & 1 & 400 & A, M \\
Hippocampus (MSD)~\cite{antonelli2022msd} & brain MRI & 2 & 400 & A, M \\
Prostate (MSD)~\cite{antonelli2022msd} & prostate MRI & 2 & 82 & A, M \\
Heart (MSD)~\cite{antonelli2022msd} & cardiac MRI & 1 & 60 & A, M \\
LiTS (MVFA)~\cite{bilic2023lits,huang2024mvfa} & liver CT & 1 & 388 & A, M \\
Spleen (MSD)~\cite{antonelli2022msd} & abdominal CT & 1 & 130 & A, M \\
RESC (MVFA)~\cite{hu2019resc,huang2024mvfa} & retinal OCT & 1 & 400 & A, M \\
BUSI~\cite{aldhabyani2020busi} & ultrasound & 2 & 234 & A, L, M \\
ISIC 2018~\cite{codella2019isic,tschandl2018ham10000} & dermoscopy & 5 & 330 & A, M \\
Kvasir-SEG~\cite{jha2020kvasir} & colonoscopy & 1 & 300 & M \\
\midrule
\multicolumn{5}{@{}l@{}}{Test: 2{,}753 present, 1{,}814 absent (A), 516 look-alike (L),} \\
\multicolumn{5}{@{}l@{}}{257 wrong side (W), 2{,}240 wrong modality (M). Calibration: 2{,}794.} \\
\bottomrule
\end{tabular}}
\end{table}

\paragraph{Data.}
\cref{tab:bench} lists the datasets, whose images and masks we reuse (MSD: Medical Segmentation Decathlon). Splits are by patient, or by image for the four datasets whose releases include no patient IDs (ChestX-Det, BUSI, ISIC 2018, Kvasir-SEG); the three datasets of the MVFA anomaly-detection benchmark~\cite{huang2024mvfa}, taken from BMAD~\cite{bao2024bmad}, share patients between their released splits, so we split them again. Absent prompts are built from the labels of each image. An \emph{absent-finding} prompt names a target of the same dataset that is not annotated in the image. A \emph{look-alike} prompt names an absent finding that can be confused with a present one: on chest X-rays, using four fixed groups (\{nodule, mass, diffuse nodules, calcification\}, \{consolidation, atelectasis, fibrosis\}, \{effusion, pleural thickening\}, \{pneumothorax, emphysema\}); on breast ultrasound, the other tumor type (``malignant breast tumor'' on an image with a benign tumor, and the reverse). A \emph{wrong-side} prompt names a lateral chest finding on the side where no instance of it is annotated (the patient's right is on the image's left). A \emph{wrong-modality} prompt names a target of another dataset whose body region cannot appear in the image. Regions that can share a field of view count as overlapping, so no test prompt asks for ``spleen'' on a liver CT; findings that occur in many organs are never used. The supplementary gives these rules, an audit of every absent label, and a review of 100 sampled test prompts by an expert in the field, who confirmed all 100 labels, including all 65 absent-finding, look-alike and wrong-side labels. All models work on 2D images; for volumetric datasets, a target is absent from a slice when its 3D reference mask has no voxel in that slice, even if it occurs elsewhere in the volume. On the four organ datasets (Hippocampus, Prostate, Heart, Spleen), an absent-finding prompt thus names an organ outside the slice rather than a missing finding. On chest X-rays and dermoscopy, absence assumes that the experts annotated every visible finding~\cite{lian2021chestxdet,codella2019isic}. For laterality we build 695 test \emph{pairs} on chest X-rays, one for every one-sided finding on 368 test images, each with its true-side and wrong-side prompt; the 257 wrong-side prompts of \cref{tab:bench} use one such finding per image.

\paragraph{What \bench adds.}
The source datasets provide masks of present targets but no absent prompts. \bench adds a presence label for every image--prompt pair, four labeled categories of absent prompt, laterality pairs, patient-level splits that remove the patient overlap of the MVFA splits, and a label audit. MIMIC-ILS~\cite{choi2026mimicils} is limited to chest X-rays. MedVeriSeg-Bench~\cite{tong2026medveriseg} spans more modalities and has clinician-reviewed negatives, but by design excludes labels of the image's own dataset, fine-grained variants and left/right counterparts. \bench includes exactly these same-anatomy cases, as absent findings, look-alikes and wrong-side prompts.
\section{\method: A Local-Evidence Presence Gate}
\label{sec:method}

\begin{figure*}[t]
\centering
\includegraphics[width=\linewidth]{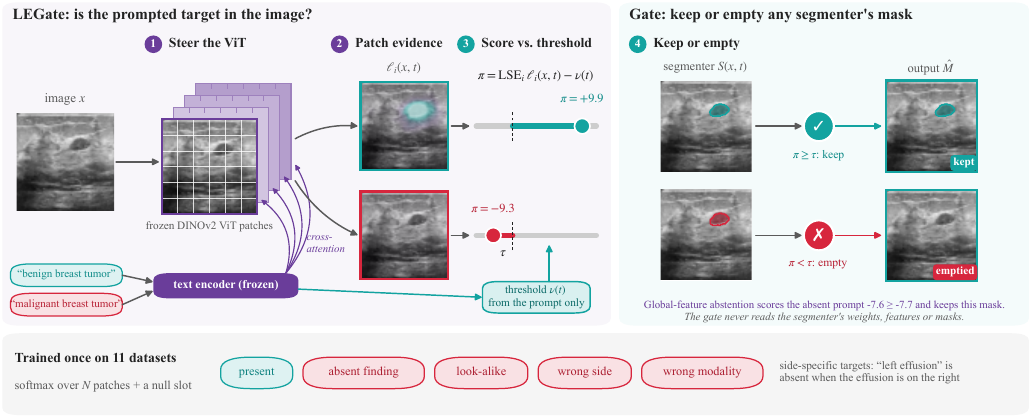}
\caption{\textbf{\method on a real test image.} (1) The prompt steers a vision transformer (ViT) with a frozen backbone through trained cross-attention in every block. (2) For the present ``benign breast tumor'', the patch evidence $\ell_i(x,t)$ is high on the lesion; for the absent ``malignant breast tumor'', no patch carries evidence. (3) \method compares the pooled patch evidence with a learned threshold $\nu(t)$ predicted from the prompt alone, which gives presence scores of $+9.9$ and $-9.3$ (dashed line: operating threshold $\tau$, set after training). (4) The mask of \msam is therefore kept for the first prompt and removed for the second. Global-feature abstention, whose learned threshold depends on the whole image, scores the absent prompt just above its operating threshold and keeps the hallucinated mask. All maps, scores and masks are real model outputs.}
\label{fig:method}
\end{figure*}

\paragraph{Gating a segmenter.}
Let $S$ be any text-prompted segmenter. \method computes a presence score $\pi(x,t)$ for the image $x$ and the prompt $t$, and outputs
\begin{equation}
\hat M(x,t)=\begin{cases} S(x,t) & \text{if } \pi(x,t)\geq\tau,\\ \emptyset & \text{otherwise,}\end{cases}
\label{eq:gate}
\end{equation}
where $\tau$ is the operating threshold of \cref{sec:problem}. The gate never sees the weights, features or masks of $S$. It is trained once and used unchanged with every segmenter, and covers the 30 target types of its training data (\cref{sec:conclusion}).

\paragraph{Prompt-conditioned patch evidence.}
We build the gate on a text-steerable vision transformer (ViT)~\cite{ruthardt2026steervit}: a frozen DINOv2 ViT-B/14~\cite{oquab2024dinov2} at $336{\times}336$ pixels ($N{=}24{\times}24$ patches), whose blocks contain cross-attention layers in which the patch features attend to the prompt's tokens from a frozen RoBERTa-large text encoder~\cite{liu2019roberta}; we start from its released weights. Because the patches attend to the prompt in every block, the feature $h_i(x,t)$ of every patch $i$ depends on the prompt. A linear head maps it to the \emph{patch evidence} $\ell_i(x,t)=w^\top h_i(x,t)+b$, which is high when patch $i$ shows the prompted target. We train only the cross-attention layers, the connector that maps text features to the ViT, the patch head and the threshold head below.

\paragraph{Presence score with a learned prompt threshold.}
To allow the model to predict that the target is absent, we add a ``nothing here'' outcome, the \emph{null slot}, with a learned score $\nu$, to the $N$ patches, and predict where the target is with a softmax over these $N{+}1$ outcomes:
\begin{equation}
p_i=\frac{e^{\ell_i}}{\sum_j e^{\ell_j}+e^{\nu}},\qquad p_\varnothing=\frac{e^{\nu}}{\sum_j e^{\ell_j}+e^{\nu}}.
\end{equation}
The log-odds that the target is present are $\pi=\log\frac{1-p_\varnothing}{p_\varnothing}=\LSE_i\ell_i-\nu$, where $\LSE_i\ell_i=\log\sum_i e^{\ell_i}$ (log-sum-exp) is a smooth maximum of the patch evidence, between $\max_i\ell_i$ and $\max_i\ell_i+\log N$. Thus $\nu$ acts as a threshold on the pooled local evidence that is learned in training, unlike the operating threshold $\tau$, which is set afterwards (\cref{sec:problem}). The main design choice is what $\nu$ may depend on. \method predicts it \emph{from the prompt only}, $\nu(t)=\mathrm{MLP}\big(\tfrac{1}{|t|}\textstyle\sum_k u_k(t)\big)$, where $u_k$ are the prompt token features after the connector and MLP is a small multilayer perceptron. $\nu(t)$ is therefore a learned threshold for each prompt, and the image enters the score only through the patch evidence. The alternative used by no-target heads and presence tokens (\cref{sec:related}), which we call \emph{global-feature abstention}, predicts $\nu$ from the encoder's global token, a single feature vector that summarizes the whole image. Its threshold can then decrease when the image looks like the correct type of scan, so the gate predicts ``present'' without stronger evidence in any region. As ViT patch features also carry global context, the prompt-only threshold is a bias toward local evidence, not a guarantee; we test it in \cref{sec:why}.

\paragraph{Training with clinical negatives.}
Each training image is paired with $k{=}4$ prompts. If the image contains annotated targets, two are present targets (sampled with replacement), including prompts with a side such as ``right pleural effusion''; images without targets receive only absent prompts. The remaining prompts are absent prompts sampled from the four categories with probabilities 0.35 (absent finding), 0.2 (look-alike), 0.2 (wrong side) and 0.25 (wrong modality). These are sampling hyperparameters of training, not frequencies of the categories in the data. For a present prompt, the target distribution spreads over the patches in proportion to the fraction $c_i$ of patch $i$ covered by the target mask; for a prompt with a side, the mask contains only the instances on that side. For an absent prompt, the target distribution puts all its mass on the null slot (grounding loss):
\begin{equation}
\mathcal{L}_{\text{gnd}}=-\!\!\sum_{t\,\text{present}}\sum_i \tfrac{c_i}{\sum_j c_j}\log p_i \;-\!\!\sum_{t\,\text{absent}}\log p_\varnothing .
\end{equation}
For lateral findings the supervision is local: the same finding is present on one side of the image and absent on the other. \method is trained with $\mathcal{L}_{\text{gnd}}$ only; two optional additions are tested in \cref{sec:ablation} and the supplementary. First, a counterfactual ranking term asks each present prompt to score higher than its hard negatives on the same image by a margin $m{=}2$: $\mathcal{L}_{\text{cf}}=\sum_{(t^+,t^-)}\max\big(0,\,m-\pi(x,t^+)+\pi(x,t^-)\big)$, with weight 0.5.

\paragraph{Describing targets.}
Second, a short description of its appearance can be appended to each rare clinical name~\cite{menon2023description,pratt2023cupl}, \eg ``spleen, a smooth uniform soft-tissue organ in the upper left abdomen on a CT scan''.
\section{Experiments}
\label{sec:exp}

\begin{figure*}[t]
\centering
\includegraphics[width=\linewidth]{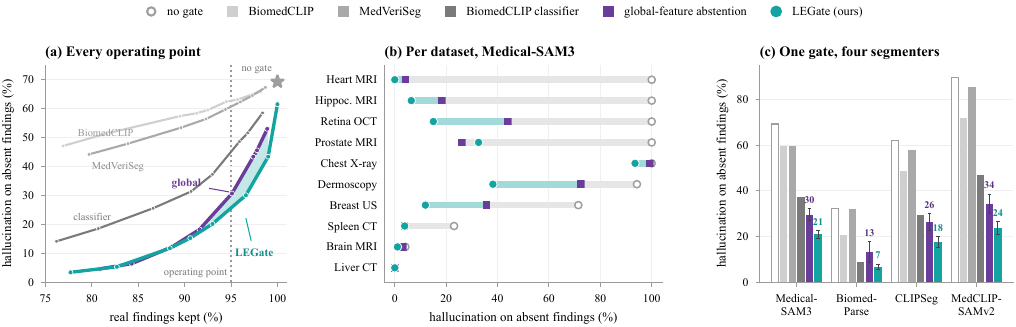}
\caption{\textbf{(a)} Hallucination on absent findings against the fraction of real findings kept on the test split, for \msam. Each curve sweeps one gate's threshold (calibration keep rates from 80\% to 99\%); the star is \msam without a gate. The shaded area is the gain of \method over global-feature abstention. \textbf{(b)} Hallucination per dataset at the operating point, for \msam; the turquoise segment is the gain of \method over global-feature abstention. Panels (a) and (b) use one training run. \textbf{(c)} The same trained gate on four segmenters from different model families (\bp: the five datasets its existence test supports). For \method and global-feature abstention, bars show the mean and error bars the standard deviation over three training runs.}
\label{fig:results}
\end{figure*}

\paragraph{Implementation details.}
One gate is trained on the training splits of all 11 datasets for 12k steps (8 images with 4 prompts each per batch), with AdamW, learning rates of $3{\times}10^{-5}$ for the pretrained steering weights and $3{\times}10^{-4}$ for new heads, 300 warm-up steps and cosine decay. Training takes about 40 minutes on one RTX 5080 GPU. The gate has 465M parameters (355M in the frozen text encoder) and processes an image with all its prompts in 24\,ms, a tenth of the time of \msam. We train \method and global-feature abstention with three random seeds; \cref{tab:segmenters,tab:auroc} report their mean, other results one run.

\paragraph{Segmenters.}
We gate four segmenters with their released weights (settings in the supplementary). \textbf{\msam}~\cite{jiang2026medicalsam3} (11 datasets): its presence signal is the highest object confidence, which includes SAM~3's presence token. \textbf{\bp}~\cite{zhao2025biomedparse} (the 5 datasets its existence test supports): the $p$-value of that test. \textbf{CLIPSeg}~\cite{luddecke2022clipseg} (11 datasets): the peak of its response map (the per-pixel score map behind the mask). \textbf{MedCLIP-SAMv2}~\cite{koleilat2024medclipsamv2} (11 datasets) prompts SAM~\cite{kirillov2023sam} with a box from the saliency map of a fine-tuned BiomedCLIP and has no presence signal. We do not fine-tune any of them; \bp's training data overlap some of our source datasets (\cref{sec:conclusion}). On 2D slices with small targets their Dice (12--55) is below in-distribution results, so we compare gates by the \emph{change} in Dice ($\Delta$D).

\paragraph{Gates compared.}
All gates use the operating point of \cref{sec:problem}. \emph{Segmenter's own}: each segmenter's presence signal. \emph{Training-free}: the highest patch--text similarity of BiomedCLIP~\cite{zhang2025biomedclip}, and the training-free scoring module of MedVeriSeg~\cite{tong2026medveriseg}, re-implemented on the segmenter's response map. We exclude its routed verification by a vision--language agent, which introduces additional language-model inference costs~\cite{shokoufa2026multilevel}. \emph{Trained with the same data, prompts, clinical negatives and training budget as \method}: a classifier on frozen BiomedCLIP features (image embedding, text embedding and their product), and global-feature abstention, which shares \method's encoder and differs only in predicting the threshold $\nu$ from the global token.
\begin{figure*}[t]
\centering
\includegraphics[width=\linewidth]{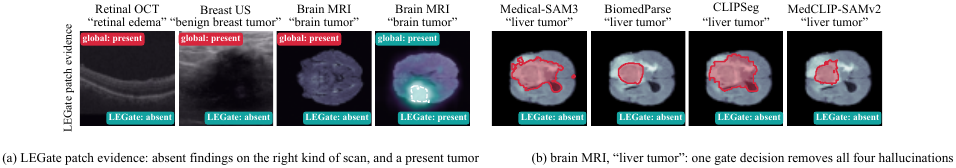}
\caption{\textbf{Examples from the test split.} \textbf{(a)} Patch evidence of \method relative to its prompt threshold, $\ell_i-\nu(t)$ (brighter: more evidence for the prompt). In the first three images the named finding is absent from the correct type of scan; global-feature abstention accepts these prompts, but no patch carries evidence, so \method rejects them. For a present tumor (right; dashed line: ground truth), the evidence is high on the lesion. \textbf{(b)} Asked for a liver tumor on a brain MRI, all four segmenters outline the brain tumor. One decision of the gate removes all four masks.}
\label{fig:locality}
\end{figure*}

\subsection{One gate for four segmenters}
\label{sec:main}

\begin{table}[t]
\centering
\scriptsize
\setlength{\tabcolsep}{2pt}
\caption{\textbf{One gate, four segmenters} (test split, mean over datasets). The same trained \method is applied unchanged to each segmenter, and every gate keeps at least 95\% of the real calibration findings. Abs.: hallucination on absent findings (\%). W.m.: hallucination on wrong-modality prompts (\%). $\Delta$D: change in Dice on present targets. own: the segmenter's presence signal. B.CLIP: BiomedCLIP patch similarity. MVS: MedVeriSeg scoring module. clf.: classifier on BiomedCLIP features trained with our data. global: global-feature abstention. global and \method: mean of three training runs. own on \msam: at the operating point its presence head rejects real findings but almost no absent prompt whose mask exceeds 0.5\%, so hallucination is unchanged while Dice drops. Look-alike and wrong-side hallucination: supplementary. $\ddagger$: at its documented rule ($p{\geq}0.05$), the existence test of \bp reaches 8.2 / 0.6 but keeps only 55\% of real brain tumors and 49\% of retinal edema ($\Delta$D $-$6.1).}
\label{tab:segmenters}
\fitwidth{%
\begin{tabular}{@{}llcccccc>{\columncolor{oursbg}}c@{}}
\toprule
Segmenter & & none & own & B.CLIP & MVS & clf. & global & \method \\
\midrule
\msam & Abs. & 69.3 & 69.3 & 59.5 & 59.7 & 37.3 & 29.7 & \best{21.0} \\
(11 datasets) & W.m. & 80.6 & 80.6 & 14.1 & 71.6 & 2.7 & 4.1 & \best{1.1} \\
 & $\Delta$D & -- & $-$0.4 & $-$1.9 & $-$0.8 & $-$1.1 & $-$1.2 & $-$1.3 \\
\midrule
\bp & Abs. & 32.2 & 32.2$^\ddagger$ & 20.9 & 32.2 & 9.1 & 13.2 & \best{6.7} \\
(5 datasets) & W.m. & 55.3 & 55.3$^\ddagger$ & 10.7 & 55.3 & \best{0.2} & 1.4 & \best{0.2} \\
 & $\Delta$D & -- & 0.0 & $-$5.1 & 0.0 & $-$4.7 & $-$0.5 & $-$0.8 \\
\midrule
CLIPSeg & Abs. & 62.1 & 61.8 & 48.6 & 57.9 & 29.7 & 26.3 & \best{17.7} \\
(11 datasets) & W.m. & 53.6 & 53.5 & 8.0 & 51.7 & 2.4 & 2.3 & \best{0.6} \\
 & $\Delta$D & -- & 0.0 & $-$0.3 & $-$0.1 & $-$0.5 & $-$0.1 & $-$0.2 \\
\midrule
MedCLIP- & Abs. & 89.6 & -- & 71.7 & 85.4 & 46.8 & 34.4 & \best{23.7} \\
SAMv2 (11) & W.m. & 92.1 & -- & 14.9 & 85.6 & 4.3 & 4.8 & \best{1.3} \\
 & $\Delta$D & -- & -- & $-$0.6 & $-$0.6 & $-$0.4 & $-$0.1 & $-$0.1 \\
\bottomrule
\end{tabular}}
\end{table}

\cref{tab:segmenters} and \cref{fig:results}c apply the \emph{same} trained \method to all four segmenters.

\textbf{The segmenters' own presence signals are ineffective} at an operating point that retains real findings. The presence head of \msam leaves 69.3\% of absent findings and 80.6\% of wrong-modality prompts segmented. The existence test of \bp has no effect: many real tumors receive low $p$-values, so a threshold that keeps 95\% of real findings leaves hallucination unchanged. At its documented rule ($p{\geq}0.05$), it discards about half of the real tumors.

\textbf{Training-free gates remove a minority of hallucinations.} On \msam, BiomedCLIP patch similarity and MedVeriSeg leave 59.5\% and 59.7\% of absent findings segmented.

\textbf{\method has the lowest absent-finding hallucination on every segmenter.} It reduces hallucination on absent findings by 3.3$\times$, 4.8$\times$, 3.5$\times$ and 3.8$\times$, reduces wrong-modality hallucination to at most 1.3\%, and costs 0.1--1.3 Dice points on average over datasets. The classifier trained on BiomedCLIP features with the same data remains at 37.3\% on \msam and 46.8\% on MedCLIP-SAMv2. On \bp, where the classifier performs best (9.1\%), it loses 4.7 Dice points, compared with 0.8 for \method. With global-feature abstention, which has the same encoder, data and loss, absent-finding hallucination is 6--11 points higher on every segmenter (per dataset: \cref{fig:results}b). MedCLIP-SAMv2 always prompts SAM with a box and has no mechanism to reject an absent target; \method reduces its hallucination from 89.6\% to 23.7\%, with almost no change in Dice ($-$0.1). On chest X-rays, look-alike and wrong-side prompts remain unsolved at the shared threshold: with or without \method, 96--100\% of them are segmented (supplementary).

\textbf{The gate rarely discards real findings.} On \msam, \method keeps 92--100\% of real test findings on 10 of 11 datasets (mean of three training runs), including 91.4\% of small and 97.5\% of large findings (smallest and largest third by area). Most findings it removes (61\%) are poorly segmented without the gate (Dice below 0.2). On RESC, both \method and global-feature abstention keep 74\%, a cost of the shared threshold (supplementary).

\subsection{Where whole-image scores fall short}
\label{sec:why}

\begin{table}[t]
\centering
\scriptsize
\setlength{\tabcolsep}{2.2pt}
\caption{\textbf{Presence detection without a threshold} (test split). AUROC of real findings against each category of absent prompt. Absent and wrong modality: mean over datasets; look-alike: chest X-ray (BUSI look-alike hallucination: supplementary). $^\ast$Wrong side: on 695 chest X-ray pairs, the fraction in which the true-side prompt scores higher (chance: 50). global and \method: mean of three training runs.}
\label{tab:auroc}
\fitwidth{%
\begin{tabular}{@{}lcccc@{}}
\toprule
Presence score & Absent & Look-alike & Wr.\ side$^\ast$ & Wr.\ mod. \\
\midrule
\msam presence head & 61.1 & 46.1 & 47.2 & 55.8 \\
MedVeriSeg scoring~\cite{tong2026medveriseg} & 60.3 & 51.0 & -- & 64.4 \\
BiomedCLIP patch sim.~\cite{zhang2025biomedclip} & 66.5 & 65.0 & 65.5 & 94.9 \\
BiomedCLIP classifier (global) & 84.2 & 65.9 & 66.5 & 98.3 \\
global-feature abstention & 92.2 & \best{72.1} & 65.9 & 98.7 \\
\rowcolor{oursbg}\method (ours) & \best{93.4} & 71.3 & \best{70.2} & \best{99.2} \\
\bottomrule
\end{tabular}}
\end{table}

\paragraph{Whole-image scores identify the scan better than the finding.}
\cref{tab:auroc} removes the threshold and measures how well each presence score ranks real findings above each category of absent prompt. The classifier trained on the global BiomedCLIP embedding separates real findings from wrong-modality prompts (98.3 AUROC) much better than from absent findings (84.2). The patch similarity of BiomedCLIP is local, but its patch features do not depend on the prompt, and it is weaker on both (94.9 and 66.5). The presence head of \msam is close to chance for every category. \method gives the best separation of real findings from absent findings (93.4) and from wrong-modality prompts (99.2); on chest X-ray look-alikes it is close to global-feature abstention (71.3 vs.\ 72.1). Global-feature abstention, which shares its encoder, data and loss, ranks absent findings nearly as well (92.2 vs.\ 93.4). Its higher hallucination at the operating point (29.7\% vs.\ 21.0\%, \cref{tab:segmenters}) therefore comes largely from scores that are less comparable across prompts, so one shared threshold suits it less well (\cref{tab:calib}). \method ranks the true side above the wrong side in 70.2\% of chest X-ray pairs, compared with 65.9\% for global-feature abstention.

\paragraph{What the gate looks at.}
The advantage comes from findings, not organs (\cref{fig:locality}a): on the six datasets of findings or lesions, \method reduces the absent-finding hallucination of \msam from 61.6\% to 26.6\% (global-feature abstention: 42.4\%), while on the four organ datasets the two gates are close (10.7\% for \method, 13.1\% for global-feature abstention; one training run). The advantage holds at every operating point and grows when more real findings must be kept (\cref{fig:results}a): when about 97\% are kept, \msam hallucinates on 30\% with \method and on 43\% with global-feature abstention.

\begin{table}[t]
\centering
\footnotesize
\setlength{\tabcolsep}{3.5pt}
\caption{\textbf{One threshold for all prompts.} Absent findings accepted by the presence score (\%, test split, mean over datasets, one training run) when 95\% of real findings are kept, with one threshold for all prompts (set on the calibration split), or with a threshold per dataset set on the test data ($^\ast$oracle). Cost: the increase caused by sharing one threshold, computed before rounding.}
\label{tab:calib}
\fitwidth{%
\begin{tabular}{@{}lccc@{}}
\toprule
Trained gate & one threshold & per dataset$^\ast$ & cost $\downarrow$ \\
\midrule
BiomedCLIP + classifier & 63.4 & 55.5 & 7.8 \\
BiomedCLIP + local head & 68.8 & 58.8 & 10.1 \\
global-feature abstention & 40.6 & 29.9 & 10.6 \\
\rowcolor{oursbg}\method (ours) & \best{32.0} & \best{25.7} & \best{6.3} \\
\bottomrule
\end{tabular}}
\end{table}

\paragraph{One threshold for all prompts.}
With one shared threshold, the fraction of real findings kept differs between datasets; \cref{tab:calib} separates this effect from score quality. When every gate keeps exactly 95\% of the real findings in every dataset, \method still accepts the fewest absent findings (25.7\% vs.\ 29.9\% for global-feature abstention). This also holds after the segmenter's mask is applied (supplementary). The scores of \method are also the most comparable of the trained gates across prompts: sharing one threshold costs \method 6.3 points and the other trained gates 7.8--10.6 points.

\subsection{What matters in the gate}
\label{sec:ablation}

\begin{table}[t]
\centering
\footnotesize
\setlength{\tabcolsep}{4pt}
\caption{\textbf{Design choices} on \msam (test split, mean over datasets, one training run). All gates share data, prompts, negatives and budget. $\Delta$ is computed before rounding.}
\label{tab:main}
\fitwidth{%
\begin{tabular}{@{}lcccc@{}}
\toprule
& \multicolumn{2}{c}{Present} & \multicolumn{2}{c}{Halluc.\ (\%) $\downarrow$} \\
\cmidrule(lr){2-3}\cmidrule(l){4-5}
Gate on \msam & Dice & $\Delta$ & Absent & Wr.\ mod. \\
\midrule
none & 35.7 & -- & 69.3 & 80.6 \\
\midrule
\multicolumn{5}{@{}l}{\textit{frozen BiomedCLIP, trained heads}} \\
classifier on global embedding & 34.5 & $-$1.1 & 37.3 & 2.7 \\
local head on patch tokens & 34.1 & $-$1.5 & 43.0 & 1.7 \\
\midrule
\multicolumn{5}{@{}l}{\textit{text-steerable encoder}} \\
no null slot (localize only) & 33.2 & $-$2.5 & 58.0 & 53.9 \\
late fusion & 35.3 & $-$0.4 & 46.1 & 68.9 \\
global-feature abstention & 34.6 & $-$1.0 & 30.7 & 2.6 \\
\rowcolor{oursbg}\method (ours) & 34.0 & $-$1.6 & \best{20.2} & 1.2 \\
\method + descriptions & 33.9 & $-$1.8 & 22.4 & \best{0.6} \\
\bottomrule
\end{tabular}}
\end{table}

\cref{tab:main} evaluates the main design choices; three are important.

\textbf{Training for absence is essential.} Without the null slot, the encoder is trained only to localize present targets and presence is scored by peak patch evidence; this evidence remains high for absent targets, and hallucination remains at 58.0\%.

\textbf{Prompt-conditioned patch features perform best.} \emph{Late fusion}, which adds the prompt only after the image is encoded, reaches 46.1\% and leaves 68.9\% of wrong-modality prompts segmented. On BiomedCLIP, whose patch features do not depend on the prompt, a local head is worse than a classifier on the global embedding (43.0\% vs.\ 37.3\%).

\textbf{A prompt-only threshold performs best.} With everything else equal, a threshold predicted from the prompt (20.2\%) is better than a threshold predicted from the global token (30.7\%). Neither a head on how much the prompt changes each patch feature (30.5\%) nor global-feature abstention trained with the ranking term (29.1\%) closes this gap (supplementary).

\paragraph{Robustness.}
\method has lower absent-finding hallucination than global-feature abstention in all 12 segmenter--run pairs, with smaller variance (\eg 21.0$\pm$1.6\% vs.\ 29.7$\pm$2.6\% on \msam). The 95\% bootstrap interval of the reduction over test images excludes zero on every segmenter (\eg 10.4 points, [8.4, 12.6], on \msam; one training run).

\subsection{External datasets}
\label{sec:external}

\begin{table}[t]
\centering
\footnotesize
\setlength{\tabcolsep}{2.6pt}
\caption{\textbf{External datasets}, never used to train any gate. W.m.: wrong-modality hallucination of \msam (\%). Kept: fraction of real findings kept (\%). Gates are not retrained; each threshold is re-set on 20 random images that contain the target (keep 95\%). Results on all other images, mean of 5 draws.}
\label{tab:external}
\fitwidth{%
\begin{tabular}{@{}lccccccc@{}}
\toprule
& \multicolumn{2}{c}{BUS-BRA} & \multicolumn{2}{c}{OCT2017} & \multicolumn{2}{c}{RSNA} & Mean \\
\cmidrule(lr){2-3}\cmidrule(lr){4-5}\cmidrule(lr){6-7}\cmidrule(l){8-8}
Gate on \msam & Kept & W.m. & Kept & W.m. & Kept & W.m. & W.m. \\
\midrule
none & 100 & 73.5 & 100 & 91.4 & 100 & 94.3 & 86.4 \\
own presence head & 92.7 & 65.8 & 91.4 & 40.3 & 93.1 & 89.3 & 65.1 \\
BiomedCLIP patch sim. & 91.3 & 20.2 & 84.4 & 1.2 & 92.9 & 0.0 & 7.1 \\
MedVeriSeg scoring & 89.4 & 57.8 & 92.6 & 32.9 & 94.2 & 89.7 & 60.1 \\
global-feature abstention & 86.9 & 7.2 & 85.0 & 22.3 & 89.0 & 0.0 & 9.8 \\
\rowcolor{oursbg}\method (ours) & 85.9 & 6.7 & 85.0 & 6.4 & 89.3 & 0.7 & \best{4.6} \\
\bottomrule
\end{tabular}}
\end{table}

We test the gate on three datasets never used for training: BUS-BRA~\cite{gomezflores2024busbra} (breast ultrasound), OCT2017~\cite{kermany2018oct} (retinal OCT) and RSNA Pneumonia~\cite{shih2019rsna} (chest X-ray; same NIH source~\cite{wang2017chestxray8} as ChestX-Det, so patients may overlap), with wrong-modality prompts under the body-region rule (details in the supplementary). \method reduces the wrong-modality hallucination of \msam from 65.1\% with its own presence head to 4.6\%, the lowest of all gates, and keeps 85--89\% of real findings (\cref{tab:external}); retention is below 95\% because a threshold set from 20 images is noisy. Wrong-modality prompts are the easier case: BiomedCLIP patch similarity reaches 7.1\%. Same-modality absent findings are harder at new sites (AUROC 74--93, no better than global-feature abstention); fine-tuning on 32 labeled site images raises the OCT2017 AUROC from 77 to 91 (supplementary).
\section{Limitations and Conclusion}
\label{sec:conclusion}

\paragraph{Limitations.}
The gate recognizes the 30 target types of its training data; a new type requires labeled images (16 positive and 16 negative images per dataset already improve results; supplementary). On chest X-rays, absent findings, look-alikes and wrong-side prompts remain difficult for every gate we evaluated. \bp's training data overlap some of our datasets. The benchmark is 2D; volumetric segmenters may behave differently. Absence labels come from the original expert annotations; an expert confirmed all 100 sampled labels.

\paragraph{Conclusion.}
Text-prompted segmenters should be evaluated on absent targets before they are deployed in clinical pipelines. \bench provides such an evaluation, on which segmenters from four model families frequently hallucinate. A lightweight external gate, \method, removes most of these hallucinations at a small mean cost in Dice. Upon publication of the paper, we will release the benchmark, gate weights and code to support the development of segmenters that recognize when to return an empty mask.

\section*{LLM Usage Statement}
We used LLMs (Claude, GPT) to assist with code and with
editing the text. The authors designed the study and verified
all experiments, numbers, and claims.

{
    \linespread{0.965}\small
    \bibliographystyle{ieeenat_fullname}
    \bibliography{main}
}

\clearpage
\renewcommand{\topfraction}{0.9}\renewcommand{\bottomfraction}{0.8}\renewcommand{\textfraction}{0.07}
\renewcommand{\floatpagefraction}{0.8}\renewcommand{\dbltopfraction}{0.9}\renewcommand{\dblfloatpagefraction}{0.8}
\setcounter{topnumber}{4}\setcounter{bottomnumber}{2}\setcounter{totalnumber}{6}\setcounter{dbltopnumber}{3}
\setlength{\textfloatsep}{12pt plus 2pt minus 4pt}\setlength{\dbltextfloatsep}{12pt plus 2pt minus 4pt}
\setlength{\floatsep}{10pt plus 2pt minus 2pt}\setlength{\dblfloatsep}{10pt plus 2pt minus 2pt}
\setcounter{section}{0}
\setcounter{subsection}{0}
\setcounter{table}{0}
\setcounter{figure}{0}
\setcounter{algorithm}{0}
\setcounter{equation}{0}
\renewcommand{\thesection}{S\arabic{section}}
\renewcommand{\thetable}{S\arabic{table}}
\renewcommand{\thefigure}{S\arabic{figure}}
\renewcommand{\thealgorithm}{S\arabic{algorithm}}
\renewcommand{\theequation}{S\arabic{equation}}
\providecommand{\theHsection}{}
\renewcommand{\theHsection}{supp.\arabic{section}}
\providecommand{\theHtable}{}
\renewcommand{\theHtable}{supp.\arabic{table}}
\providecommand{\theHfigure}{}
\renewcommand{\theHfigure}{supp.\arabic{figure}}
\providecommand{\theHalgorithm}{}
\renewcommand{\theHalgorithm}{supp.\arabic{algorithm}}
\providecommand{\theHequation}{}
\renewcommand{\theHequation}{supp.\arabic{equation}}

\crefname{algorithm}{Alg.}{Algs.}\Crefname{algorithm}{Algorithm}{Algorithms}
\raggedbottom
\maketitlesupplementary

This supplement follows the order of the main paper. For each statement that points here, we give the protocol, the full results and additional checks. \cref{tab:s_map} shows where to find each item. Unless we state otherwise, all numbers are on the test split of \bench and use the paper's operating point: the gate keeps 95\% of the real calibration findings (Sec.~3). When we report a single training run, it is run 0, the run the paper reports; \cref{tab:s_seeds} gives all three runs. Section, table, figure and equation numbers without the prefix ``S'' refer to the main paper.

\begin{table}[h]
\centering\footnotesize\setlength{\tabcolsep}{2.4pt}
\caption{\textbf{Where the supplement supports the paper.} Paper: section or table of the main paper. Supp.: section of this supplement, with its main table, figure or algorithm.}
\label{tab:s_map}
\begin{tabular}{@{}l>{\raggedright\arraybackslash}p{3.95cm}>{\raggedright\arraybackslash}p{1.95cm}@{}}
\toprule
Paper & Statement & Supp. \\
\midrule
Sec.~3 & datasets, construction rules, audit of every absent label, expert review of 100 prompts & \ref{sec:s_bench}, Fig.~\ref{fig:s_bench}, Tabs.~\ref{tab:s_rules},\,\ref{tab:s_audit} \\
Sec.~3 & operating point; one threshold for all prompts & \ref{sec:s_formal}, Alg.~\ref{alg:s_gate} \\
Sec.~5 & settings of all segmenters and gates & \ref{sec:s_protocol}, Tab.~\ref{tab:s_hparams} \\
Sec.~5.1 & lower absent-finding hallucination than global-feature abstention, per dataset; wrong modality; Dice & \ref{sec:s_perdataset}, Figs.~\ref{fig:s_perdataset}--\ref{fig:s_gaincost} \\
Tabs.~2,\,3 & look-alike, wrong side, BUSI look-alikes & \ref{sec:s_perdataset}, Tab.~\ref{tab:s_kinds} \\
Sec.~5.1 & real findings kept and removed; RESC & \ref{sec:s_retention}, Fig.~\ref{fig:s_retention} \\
Sec.~5.2 & scan \vs finding; gain from findings; one threshold; after the mask & \ref{sec:s_why}, Fig.~\ref{fig:s_where} \\
Sec.~5.3 & every gate; ranking term, descriptions, steering-difference head; runs; bootstrap & \ref{sec:s_design}, Tab.~\ref{tab:s_controls}, Fig.~\ref{fig:s_gatemap} \\
Sec.~5.4 & external datasets; 32 site images & \ref{sec:s_external}, Fig.~\ref{fig:s_external} \\
Sec.~6 & a new target type: 16 + 16 labeled images & \ref{sec:s_new}, Fig.~\ref{fig:s_newdata} \\
Secs.~5,\,6 & inference cost; release & \ref{sec:s_cost}, Fig.~\ref{fig:s_cost}; \ref{sec:s_release} \\
\bottomrule
\end{tabular}
\end{table}

\section{\bench details}
\label{sec:s_bench}

\begin{figure*}[t]
\centering
\includegraphics[width=\linewidth]{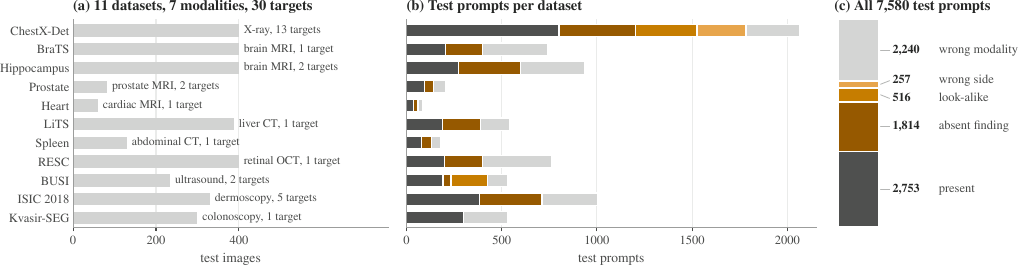}
\caption{\textbf{\bench at a glance.} (a) The 11 datasets with their modality, number of target types and test images (Tab.~1). (b) Test prompts per dataset and category (\cref{tab:s_counts}). Ten of the 11 datasets are tested with absent findings on their own type of scan, not only with wrong-modality prompts. ChestX-Det adds look-alikes and wrong-side prompts, and BUSI adds look-alikes. Every Kvasir-SEG image shows its only target type. (c) All test prompts by category.}
\label{fig:s_bench}
\end{figure*}

\cref{fig:s_bench} summarizes the benchmark: 11 datasets, 7 modalities, 30 target types and 7{,}580 test prompts.

\paragraph{Target vocabulary.}
Each dataset contributes its annotated targets, named in plain clinical English:
ChestX-Det: atelectasis, calcification, cardiomegaly, consolidation, diffuse nodules, emphysema, fibrosis, lung mass, lung nodule, pleural effusion, pleural thickening, pneumothorax, rib fracture;
BraTS: brain tumor; LiTS: liver tumor; RESC: retinal edema; BUSI: benign / malignant breast tumor;
ISIC 2018: globules, milia-like cysts, negative network, pigment network, streaks; Kvasir-SEG: colon polyp;
Hippocampus: anterior / posterior hippocampus; Prostate: prostate peripheral / transition zone; Heart: left atrium; Spleen: spleen.
These are the 30 target types of Sec.~4. Every benchmark prompt is one of these names (\bp receives the matching name from its own vocabulary). The description variant of \method appends a short description to rare clinical names (Sec.~4). Lateral chest findings are also prompted with a side (``left pleural effusion'').

\paragraph{Volumes as 2D slices.}
All segmenters and gates operate on 2D images, so \bench is a 2D benchmark (Sec.~6). We use the six volumetric datasets (BraTS, LiTS, Hippocampus, Prostate, Heart, Spleen) slice by slice. Each slice is one image. A target is \emph{present} on a slice if its 3D reference mask has at least one voxel in that slice, and \emph{absent} otherwise. These six datasets are split by patient, so all slices from one volume stay in the same split. Secs.~3 and~4 therefore apply to each slice without change.

\paragraph{Label provenance.}
Every absent label comes from the original expert annotations (\cref{tab:s_rules}):
\begin{itemize}
\item \textbf{ChestX-Det} annotates all 13 findings on every image; a finding is absent when it is not annotated~\cite{lian2021chestxdet}. A look-alike names an absent finding from the same group as a present one, with four fixed groups: \{nodule, mass, diffuse nodules, calcification\}, \{consolidation, atelectasis, fibrosis\}, \{effusion, pleural thickening\} and \{pneumothorax, emphysema\} (Sec.~3).
\item \textbf{ISIC 2018} gives a mask for each of its five attributes on every image; an attribute is absent when its mask is empty~\cite{codella2019isic}.
\item \textbf{BUSI} labels each image as benign, malignant or normal. A tumor prompt on a normal image is an absent finding; a prompt for the other tumor type is a look-alike.
\item \textbf{RESC} and \textbf{Kvasir-SEG} give pixel masks, and the volumetric datasets give 3D masks (see above).
\end{itemize}

\paragraph{Splits.}
Datasets with patient identifiers (BraTS, LiTS, RESC and the four MSD datasets) are split by patient. The four datasets without identifiers (ChestX-Det, BUSI, ISIC 2018, Kvasir-SEG) are split by image (Tab.~1). BraTS, LiTS and RESC come from the MVFA benchmark, released through BMAD, whose train and test splits share patients (Sec.~3). We do not use these splits. We instead split the three datasets again by patient. No calibration or test image appears in a training split.

\paragraph{Wrong-modality prompts.}
Each dataset belongs to one body region (\cref{tab:s_regions}). A target from another dataset is a wrong-modality prompt only if its region cannot appear in the image. The regions must differ and must not form an overlapping pair in \cref{tab:s_regions}. This removes prompts whose target could in fact appear in the image. Calcification, fibrosis and diffuse nodules occur in many organs, so we never use them. On the test split, the rule removes 884 of 3{,}124 wrong-modality prompts, which leaves the 2{,}240 prompts of Tab.~1. Every wrong-modality result on the test split of \bench comes from these prompts. The operating threshold depends only on real calibration findings (\cref{eq:s_tau}), so the rule cannot change it. \cref{tab:s_counts} and \cref{fig:s_bench} give the final test prompts.

\begin{table}[t]
\centering\footnotesize\setlength{\tabcolsep}{3pt}
\caption{\textbf{Body regions for wrong-modality prompts.} A target is a wrong-modality prompt for an image only if their regions differ and do not form an overlapping pair. Calcification, fibrosis and diffuse nodules are never used.}
\label{tab:s_regions}
\begin{tabular}{@{}ll@{}}
\toprule
Region & Datasets \\
\midrule
chest & ChestX-Det, Heart \\
abdomen & LiTS, Spleen \\
pelvis & Prostate \\
brain & BraTS, Hippocampus \\
breast & BUSI \\
eye & RESC \\
skin & ISIC 2018 \\
colon & Kvasir-SEG \\
\midrule
\multicolumn{2}{@{}l@{}}{Overlapping pairs: chest--abdomen, chest--breast,} \\
\multicolumn{2}{@{}l@{}}{abdomen--pelvis, abdomen--colon, pelvis--colon} \\
\bottomrule
\end{tabular}
\end{table}

\paragraph{Wrong-side prompts and left/right pairs.}
A wrong-side prompt names a lateral chest finding on a side with no annotated instance, however small (the patient's right is on the image's left). Each image gets one wrong-side prompt: a randomly chosen finding that is annotated on only one side (257 prompts). The 695 left/right pairs instead cover every such finding on 368 test images, each with its true-side and wrong-side prompt. They measure ranking without using a threshold (Tab.~3).

\begin{table}[t]
\centering\footnotesize\setlength{\tabcolsep}{3.6pt}
\caption{\textbf{Test prompts of \bench} per dataset and category (wrong modality: after the body-region rule). Every Kvasir-SEG image shows a polyp, its only target type, so it has no absent findings.}
\label{tab:s_counts}
\begin{tabular}{@{}lrrrrr@{}}
\toprule
Dataset & Present & Absent & Look-alike & Wr.\ side & Wr.\ mod. \\
\midrule
ChestX-Det & 801 & 400 & 324 & 257 & 284 \\
BraTS & 206 & 194 & -- & -- & 343 \\
Hippocampus & 273 & 327 & -- & -- & 333 \\
Prostate & 96 & 46 & -- & -- & 65 \\
Heart & 36 & 24 & -- & -- & 26 \\
LiTS & 189 & 199 & -- & -- & 153 \\
Spleen & 78 & 52 & -- & -- & 50 \\
RESC & 200 & 200 & -- & -- & 360 \\
BUSI & 192 & 42 & 192 & -- & 103 \\
ISIC 2018 & 382 & 330 & -- & -- & 294 \\
Kvasir-SEG & 300 & -- & -- & -- & 229 \\
\midrule
Total & 2{,}753 & 1{,}814 & 516 & 257 & 2{,}240 \\
\bottomrule
\end{tabular}
\end{table}

\paragraph{Label audit.}
We checked every absent prompt against the original annotations. \cref{tab:s_audit} lists the checks and outcomes. All reported numbers use two conservative rules. A wrong-side prompt is used only if the finding has no annotated instance on that side. A BUSI prompt for the other tumor type counts as a look-alike, not an absent finding.

\begin{table}[t]
\centering\footnotesize\setlength{\tabcolsep}{2pt}
\caption{\textbf{Every absent label and the rule that defines it} (test prompts). Together the rows cover all 1{,}814 absent findings, 516 look-alikes and 257 wrong-side prompts of \cref{tab:s_counts}. Wrong-modality prompts follow the body-region rule for every dataset (\cref{tab:s_regions}).}
\label{tab:s_rules}
\fitwidth{%
\begin{tabular}{@{}llr@{}}
\toprule
Dataset & Rule on the original annotation & Prompts \\
\midrule
ChestX-Det & absent: finding not annotated & 400 \\
 & look-alike: absent, same group as a present finding & 324 \\
 & wrong side: no instance on the named side & 257 \\
BraTS, LiTS & absent: no voxel of the target in the slice & 393 \\
4 MSD datasets & absent: no voxel of the target in the slice & 449 \\
RESC & absent: no edema in the image & 200 \\
BUSI & absent: normal image & 42 \\
 & look-alike: the other tumor type & 192 \\
ISIC 2018 & absent: empty attribute mask & 330 \\
Kvasir-SEG & -- (every image shows a polyp) & -- \\
\bottomrule
\end{tabular}}
\end{table}

\begin{table}[t]
\centering\footnotesize\setlength{\tabcolsep}{2.4pt}
\caption{\textbf{Label audit.} Counts are test + calibration prompts. All counts of \cref{tab:s_counts} and all results are after these rules.}
\label{tab:s_audit}
\fitwidth{%
\begin{tabular}{@{}llr@{}}
\toprule
Check & Prompts & Outcome \\
\midrule
MSD: target voxel in the 3D label of the slice & 449 + 162 absent & 0 found \\
ISIC 2018: pixel in the original attribute mask & 330 + 110 absent & 0 found \\
ChestX-Det: finding annotated on the named side & wrong side & 6 removed \\
BUSI: prompt for the other tumor type & look-alike & rule applied \\
ChestX-Det: left/right pairs from annotated instances & 695 pairs & unaffected \\
\bottomrule
\end{tabular}}
\end{table}

\paragraph{Expert review.}
An expert in the field reviewed a stratified sample of 100 test prompts:
\begin{itemize}
\item 40 absent findings (ChestX-Det 8, ISIC 2018 6, LiTS 5, RESC 5, BraTS 4, BUSI 4, and 2 from each MSD dataset);
\item 15 look-alikes (ChestX-Det 9, BUSI 6) and 10 wrong-side prompts (ChestX-Det);
\item 25 present prompts from all 11 datasets and 10 wrong-modality prompts as controls.
\end{itemize}
For each prompt, the reviewer saw the image, the prompt, our label and every annotated target outlined on the image. The reviewer answered ``correct'', ``wrong'' or ``cannot tell from this image''. The reviewer answered ``correct'' for all 100 prompts, including all 65 absent-finding, look-alike and wrong-side labels.

\section{Operating point and presence score}
\label{sec:s_formal}

This section states the protocol of Sec.~3 and the presence score of Sec.~4 as formulas.

\paragraph{Operating threshold.}
Let $\mathcal{P}_d$ be the real findings (present instances) of dataset $d$ in the calibration split, and $\pi(x,t)$ a presence score. The share of these findings that a threshold $\tau$ keeps, and its mean over the $D$ datasets, are
\begin{align}
R_d(\tau)&=\frac{1}{|\mathcal{P}_d|}\sum_{(x,t)\in\mathcal{P}_d}\mathbf{1}\big[\pi(x,t)\geq\tau\big],\\
\bar R(\tau)&=\frac{1}{D}\sum_{d=1}^{D}R_d(\tau).
\end{align}
The operating threshold is the largest threshold that keeps 95\% on average:
\begin{equation}
\tau^\star=\max\big\{\tau:\ \bar R(\tau)\geq 0.95\big\}.
\label{eq:s_tau}
\end{equation}
This definition has three consequences.
\begin{itemize}
\item $\bar R$ only drops as $\tau$ grows, and only at the scores of real calibration findings. So $\tau^\star$ equals one of these scores and can be found in a single sweep (\cref{alg:s_gate}).
\item $\tau^\star$ uses only calibration data, is set after training, and is shared by all prompts and datasets.
\item Each dataset has the same weight, so a large dataset cannot dominate $\tau^\star$.
\end{itemize}
The same rule sets the threshold of every gate we compare (the one exception, MedVeriSeg with its published thresholds, is marked in \cref{tab:s_all}), so every gate keeps at least 95\% of the real calibration findings on average.

\paragraph{Hallucination rate.}
Let $\mathcal{A}_{c,d}$ be the test instances of absent category $c$ in dataset $d$, and $\mathcal{D}_c$ the datasets that have category $c$. Masks are compared on the $128{\times}128$ grid $\Omega$. The hallucination rate is a mean over datasets:
\begin{equation}
\begin{aligned}
H_c&=\frac{1}{|\mathcal{D}_c|}\sum_{d\in\mathcal{D}_c}\frac{1}{|\mathcal{A}_{c,d}|}\sum_{(x,t)\in\mathcal{A}_{c,d}}h(x,t),\\
h(x,t)&=\mathbf{1}\big[\,|\hat M(x,t)|\geq 0.005\,|\Omega|\,\big].
\end{aligned}
\end{equation}
Since $|\Omega|=16{,}384$, the cutoff is
\begin{equation}
0.005\,|\Omega| = 81.92 ,
\end{equation}
so a mask counts as a hallucination if it covers at least 82 pixels. As in the paper, every hallucination rate is this mean over datasets unless it is marked as pooled.

\paragraph{Dice.}
We average Dice over the real findings in each test dataset and then over datasets. A real finding that the gate rejects gets $\hat M=\emptyset$ and Dice 0. The Dice change is
\begin{equation}
\Delta\text{D}=\text{Dice}_{\text{with gate}}-\text{Dice}_{\text{segmenter alone}} .
\end{equation}

\paragraph{Presence score as log-odds.}
With the softmax over the $N$ patches and the null slot (Eq.~2),
\begin{equation}
\begin{aligned}
\frac{1-p_\varnothing}{p_\varnothing}&=\frac{\sum_j e^{\ell_j}}{e^{\nu}},\\
\pi=\log\frac{1-p_\varnothing}{p_\varnothing}&=\LSE_j\ell_j-\nu .
\end{aligned}
\end{equation}
The pooled evidence lies between the largest patch evidence and that value plus $\log N$:
\begin{equation}
\begin{gathered}
\max_j\ell_j\;\leq\;\LSE_j\ell_j\;\leq\;\max_j\ell_j+\log N,\\
\log N=\log 576\approx6.36 .
\end{gathered}
\end{equation}
At the operating point, the two trained gates keep a mask if and only if
\begin{align}
&\LSE_j\ell_j(x,t)\;\geq\;\nu(t)+\tau^\star && (\text{\method}), \label{eq:s_keep}\\
&\LSE_j\ell_j(x,t)\;\geq\;\nu(g)+\tau^\star && (\text{global-feature}), \label{eq:s_keep_g}
\end{align}
where $g$ is the global token that summarizes the whole image. Both right-hand sides are thresholds on the pooled local evidence. In \cref{eq:s_keep}, the threshold depends on the prompt, not on the image. In \cref{eq:s_keep_g}, it can drop for any image that looks like the expected type of scan, without stronger evidence in any region (Sec.~4).

\paragraph{The grounding loss trains presence and location.}
For a present prompt, let
\begin{equation}
\begin{gathered}
q_i=\frac{c_i}{\sum_j c_j},\qquad s_i=\frac{e^{\ell_i}}{\sum_j e^{\ell_j}},\\
\mathrm{sp}(z)=\log(1+e^{z})
\end{gathered}
\end{equation}
be the target distribution, the softmax over the patches alone, and the softplus function. Since
\begin{equation}
\log\Big(\sum_j e^{\ell_j}+e^{\nu}\Big)=\LSE_j\ell_j+\mathrm{sp}(-\pi),
\end{equation}
the grounding loss of Sec.~4 splits exactly into two parts:
\begin{equation}
\begin{aligned}
\mathcal{L}_{\text{gnd}}={}&\underbrace{\sum_{t\,\text{present}}\mathrm{sp}(-\pi)+\sum_{t\,\text{absent}}\mathrm{sp}(\pi)}_{\text{presence}}\\
&\underbrace{-\sum_{t\,\text{present}}\sum_i q_i\log s_i}_{\text{location}} .
\end{aligned}
\label{eq:s_split}
\end{equation}
The presence part is the logistic loss of a present-\vs-absent classifier whose logit is $\pi$, the same for every prompt. The location part is a cross-entropy that puts the evidence of a present prompt on the patches of its mask. This single objective trains $\pi$ as the log-odds of presence and $\ell_i$ as a location map, with all four categories of absent prompt as negatives.

\begin{algorithm}[t]
\caption{Setting the operating threshold and gating.}
\label{alg:s_gate}
\small
\begin{algorithmic}[1]
\Require trained gate ($\ell_i$, $\nu$); calibration sets $\mathcal{P}_1,\dots,\mathcal{P}_D$; segmenter $S$
\State $\pi(x,t)\gets\LSE_i\,\ell_i(x,t)-\nu(t)$ for all $(x,t)\in\bigcup_d\mathcal{P}_d$
\State $\tau^\star\gets$ largest calibration score $\tau$ with $\bar R(\tau)\geq0.95$ \Comment{\cref{eq:s_tau}}
\Statex \textit{Test time, image $x$ with prompts $t_1,\dots,t_K$:}
\State compute $\pi(x,t_k)$ for all $k$ in one batch
\State $\hat M_k\gets S(x,t_k)$ if $\pi(x,t_k)\geq\tau^\star$, else $\hat M_k\gets\emptyset$ \Comment{Eq.~1}
\end{algorithmic}
\end{algorithm}

\section{Protocols}
\label{sec:s_protocol}

\paragraph{Common protocol.}
Each segmenter returns a response map for each image--prompt pair, which we store at $128{\times}128$.
\begin{itemize}
\item \textbf{Mask.} The mask is the map above a threshold. We set this threshold per segmenter and dataset (shared by all targets in the dataset) to maximize mean Dice on the present calibration prompts, among 40 candidates at quantiles 0.5--0.995 of the calibration map values.
\item \textbf{Gate.} The gate keeps or removes the mask using the threshold $\tau^\star$ from \cref{eq:s_tau}.

\item \textbf{Rejected findings.} A real finding rejected by the gate receives a Dice score of zero. As in prior work on image restoration~\cite{Aryashad_2026_WACV}, we evaluate the effect of the intervention on downstream segmentation performance.

\end{itemize}

\paragraph{Segmenters.}
\cref{tab:s_segmenters} summarizes the four segmenters. Details follow:
\begin{itemize}
\item \textbf{\msam} receives the target name as its concept prompt. Its presence signal is the highest query score, which already includes SAM~3's presence token.
\item \textbf{\bp} uses its own vocabulary on the five datasets its existence test supports (BraTS, LiTS, Spleen, RESC, Kvasir-SEG, which contain no look-alike or wrong-side prompts); its presence signal is the adjusted $p$-value of its Kolmogorov--Smirnov test. In Tab.~2 this signal is thresholded at our operating point. At its documented rule ($p\geq0.05$), it reaches 8.2\% absent-finding and 0.6\% wrong-modality hallucination, but keeps only 55\% of real brain tumors and 49\% of real retinal edema ($\Delta$D $-$6.1; Tab.~2, footnote $\ddagger$).
\item \textbf{CLIPSeg} (\texttt{clipseg-rd64-refined}) receives the target name; its response map is its output map, and its presence signal is the peak of that map.
\item \textbf{MedCLIP-SAMv2} computes an M2IB saliency map from layer 9 of its fine-tuned BiomedCLIP ($\beta{=}2$, variance 0.3, 10 optimization steps). The map is split into two clusters with $k$-means, and the largest foreground component gives a box prompt for SAM ViT-H, whose mask is the response map. Peak saliency is normalized to 1 for each image, so it carries no presence signal. We use its released code and weights with the settings of its zero-shot script.
\end{itemize}

\begin{table}[t]
\centering\footnotesize\setlength{\tabcolsep}{2pt}
\caption{\textbf{Segmenters}, all with their released weights and without fine-tuning.}
\label{tab:s_segmenters}
\fitwidth{%
\begin{tabular}{@{}l>{\raggedright\arraybackslash}p{2.15cm}>{\raggedright\arraybackslash}p{2.45cm}>{\raggedright\arraybackslash}p{2.1cm}@{}}
\toprule
Segmenter & Weights & Response map & Presence signal \\
\midrule
\msam & 2D checkpoint & max over queries of score $\times$ mask probability & highest query score (with presence token) \\
\bp & v1 2D model & its output map (5 datasets) & $p$-value of its existence test \\
CLIPSeg & \texttt{clipseg-}\linebreak[0]\texttt{rd64-refined} & its response map & peak of the map \\
MedCLIP-SAMv2 & fine-tuned BiomedCLIP, SAM ViT-H & SAM mask from a saliency box & none \\
\bottomrule
\end{tabular}}
\end{table}

\paragraph{Training-free baselines.}
\begin{itemize}
\item \textbf{BiomedCLIP}: cosine similarity between every projected patch token and the text embedding; presence = maximum over patches.
\item \textbf{Steerable encoder, peak logit}: the largest patch logit of the off-the-shelf steerable encoder.

\item \textbf{Steering difference.} We measure how much the prompt changes each patch feature of the off-the-shelf steerable encoder. The presence score is the mean of the top 1\% of these changes minus the median. Here, steering is induced by the prompt rather than by adding activation vectors~\cite{saadatinia2026circuitsteer,azizi2026sharp}.

\end{itemize}

\paragraph{MedVeriSeg scoring.}
We implement its three scores on the segmenter's response map, after normalizing the map by its 50th and 95th percentiles. After Gaussian smoothing ($\sigma{=}1$), the active region is the set of pixels of the normalized map $\tilde m$ with
\begin{equation}
\tilde m_i>\max\big(\operatorname{median}(\tilde m),\,0.1\big).
\end{equation} Let $\bar m$ be the mean of the top 1\% of $\tilde m$, $d$ the score-weighted spread of the active region, $A$ the score mass of the active region and $A_{\max}$ the part of it in the largest connected component. The strength, compactness and purity scores are
\begin{equation}
s_1=\sigma(\bar m),\quad\; s_2=e^{-d/0.25},\quad\; s_3=A_{\max}/A ,
\end{equation}
with $\sigma$ the sigmoid.
Our presence score is the product $s_1 s_2 s_3$. The published rule accepts a mask when
\begin{equation}
s_1\geq0.475,\qquad s_2\geq0.4,\qquad s_3\geq0.7 .
\end{equation}
We set the constants that the MedVeriSeg paper does not state ($\rho{=}0.01$, $\alpha{=}0.5$, $\delta_{\min}{=}0.1$, $\tau_c{=}0.25$, $\sigma{=}1$) once and kept them fixed, with no tuning on \bench. All other constants follow the paper. All MedVeriSeg results refer to this scoring module (Sec.~5).

\paragraph{Gates trained on BiomedCLIP.}
Both use frozen BiomedCLIP ViT-B/16 and PubMedBERT encoders. Images are resized to $224{\times}224$ without cropping, so masks stay aligned with the $14{\times}14$ patch grid. They use the same sampler, prompts, clinical negatives, batch size, 12k steps and schedule as \method, and train only small heads (AdamW, learning rate $3{\times}10^{-4}$).
\begin{itemize}
\item The \emph{classifier} is a three-layer MLP on the image embedding, the text embedding and their product, trained with binary cross-entropy on present \vs absent prompts.
\item The \emph{local head} scores every projected patch token with an MLP on [patch, text, patch$\times$text] and predicts $\nu(t)$ from the text embedding. It is trained with the same null-slot grounding loss as \method, on the mask coverage of the $14{\times}14$ grid.
\end{itemize}

\paragraph{Trained steerable gates.}
All trained steerable gates share the frozen DINOv2 ViT-B/14 and RoBERTa-L encoders, the training data, the prompt sampling, the optimizer and the 12k-step budget (Sec.~5, \cref{tab:s_hparams}). They differ only in how they model absence and where the prompt enters (\cref{tab:s_gates}):
\begin{itemize}
\item \emph{no null slot}: the original objective of the steerable encoder;
\item \emph{late fusion}: the text is fused after the image is encoded;
\item \emph{global-feature abstention}: $\nu$ is predicted from the global token;
\item \emph{\method}: $\nu$ is predicted from the prompt only.
\end{itemize}
Runs 1 and 2 differ only in the random seed, which sets the initialization of the new heads and the data sampling.

\paragraph{Training prompts.}
Each image receives $k{=}4$ prompts. An image with annotated targets gets two present prompts (sampled with replacement) and two absent prompts; an image without targets gets four absent prompts. Absent prompts are drawn from the four categories with probabilities 0.35, 0.2, 0.2 and 0.25 (absent finding, look-alike, wrong side, wrong modality). These probabilities set how often each category serves as a training negative. They are not the category frequencies in \bench. Every trained gate in the paper, including the two BiomedCLIP gates, uses the same sampler, so the gates are compared under equal conditions.

\begin{table}[t]
\centering\footnotesize\setlength{\tabcolsep}{2.6pt}
\caption{\textbf{What each gate uses.} Features: the image features that score presence and whether they depend on the prompt. Threshold: what the learned threshold $\nu$ depends on. Our data: trained with \bench prompts and clinical negatives. The segmenter's own signal uses the segmenter's internals and MedVeriSeg its response map; all other gates see only the image and the prompt. Only \method combines prompt-conditioned patch features with a threshold that depends on the prompt alone; global-feature abstention differs from it only in the threshold.}
\label{tab:s_gates}
\begin{tabular}{@{}llll@{}}
\toprule
Gate & Features & Threshold & Our data \\
\midrule
segmenter's own & -- & -- & no \\
BiomedCLIP patch sim. & patches, fixed & -- & no \\
MedVeriSeg scoring & -- & -- & no \\
BiomedCLIP classifier & global, fixed & -- & yes \\
BiomedCLIP local head & patches, fixed & prompt & yes \\
global-feature abstention & patches, prompt-cond. & whole image & yes \\
\rowcolor{oursbg}\method (ours) & patches, prompt-cond. & prompt & yes \\
\bottomrule
\end{tabular}
\end{table}

\begin{table}[t]
\centering\footnotesize\setlength{\tabcolsep}{3pt}
\caption{\textbf{Training and model settings of \method} (Secs.~4 and~5). All trained steerable gates use the same settings.}
\label{tab:s_hparams}
\begin{tabular}{@{}ll@{}}
\toprule
Setting & Value \\
\midrule
image encoder & DINOv2 ViT-B/14, frozen, $336{\times}336$, $24{\times}24$ patches \\
text encoder & RoBERTa-large, frozen \\
initialization & released text-steerable ViT~\cite{ruthardt2026steervit} \\
trained & cross-attention, connector, patch head, $\nu$ head \\
parameters & 465M (355M in the frozen text encoder) \\
steps, batch & 12k; 8 images $\times$ 4 prompts \\
optimizer & AdamW, $3{\times}10^{-5}$ (steering) / $3{\times}10^{-4}$ (new heads) \\
schedule & 300 warm-up steps, cosine decay \\
absent categories & 0.35 / 0.2 / 0.2 / 0.25 \\
loss & $\mathcal{L}_{\text{gnd}}$ (optional $\mathcal{L}_{\text{cf}}$: $m{=}2$, weight 0.5) \\
runs & 3 (seeds 0, 1, 2) \\
training time & about 40 min on one RTX 5080 \\
\bottomrule
\end{tabular}
\end{table}

\section{One gate, four segmenters: every dataset}
\label{sec:s_perdataset}

\begin{figure*}[t]
\centering
\includegraphics[width=\linewidth]{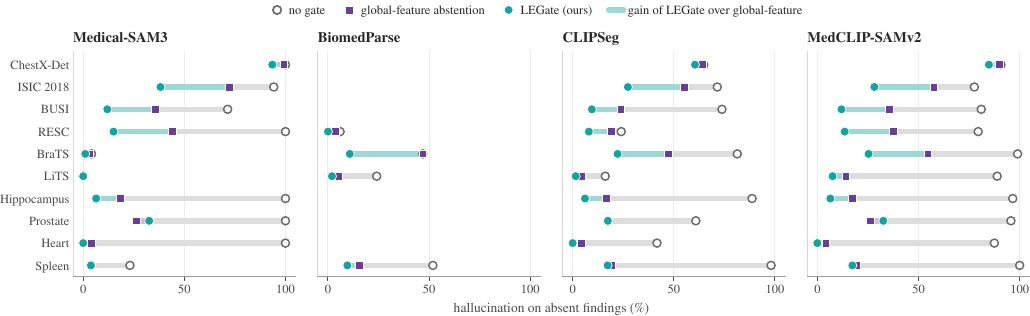}
\caption{\textbf{\method is lower than global-feature abstention on 29 of the 34 dataset--segmenter pairs and equal on 3.} Absent-finding hallucination per dataset without a gate (circle), with global-feature abstention (square) and with the same trained \method (dot). A turquoise segment marks the gain of \method. The other two pairs are both on Prostate, where the gates differ by 3 of 46 absent prompts. Values of \cref{tab:s_medsam3,tab:s_biomedparse,tab:s_clipseg,tab:s_medclipsamv2} (one training run).}
\label{fig:s_perdataset}
\end{figure*}

\cref{tab:s_medsam3,tab:s_biomedparse,tab:s_clipseg,tab:s_medclipsamv2} give the Tab.~2 results for each dataset (run 0), with one table per segmenter. \cref{fig:s_perdataset} plots the absent-finding columns. In each table, compare the global and \method columns.

\paragraph{The gain holds per dataset.}
Of the 34 dataset--segmenter pairs with absent findings, \method has lower absent-finding hallucination than global-feature abstention on 29, the same on 3, and higher on 2. Prostate is the only dataset where global-feature abstention is lower, by 3 of 46 absent prompts (12 \vs 15, on \msam and on MedCLIP-SAMv2). The largest gains are on finding datasets, \eg on \msam:
\begin{itemize}
\item ISIC 2018: 72.4\% $\to$ 38.2\%;
\item RESC: 44.0\% $\to$ 15.0\%;
\item BUSI: 35.7\% $\to$ 11.9\%.
\end{itemize}

\begin{figure*}[t]
\centering
\includegraphics[width=\linewidth]{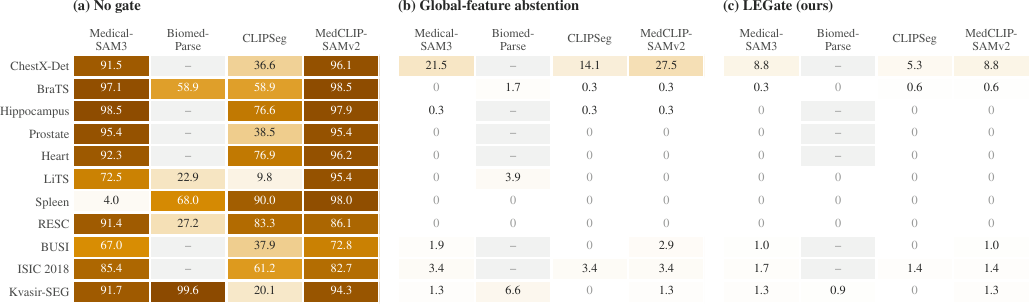}
\caption{\textbf{Wrong-modality hallucination on every dataset and segmenter} (\%, run 0, values of \cref{tab:s_medsam3,tab:s_biomedparse,tab:s_clipseg,tab:s_medclipsamv2}). Without a gate, most prompts for targets from another body region receive a mask (a). Both trained gates remove nearly all of them (b, c). \method is at or below 1.7\% on every dataset except ChestX-Det. On ChestX-Det it is less than half of global-feature abstention on each segmenter (8.8 \vs 21.5, 5.3 \vs 14.1 and 8.8 \vs 27.5). --: dataset not supported by \bp.}
\label{fig:s_wrongmod}
\end{figure*}

\paragraph{Wrong modality.}
\cref{fig:s_wrongmod} shows wrong-modality hallucination on every dataset. Without a gate, the segmenters mask most prompts for targets from other body regions. On every dataset except ChestX-Det, \method keeps this rate at or below 1.7\% for every segmenter. ChestX-Det, with 13 findings that often occur together, is the most challenging dataset for every gate. Even there, \method removes more than half of what global-feature abstention leaves.

\begin{figure}[t]
\centering
\includegraphics[width=\linewidth]{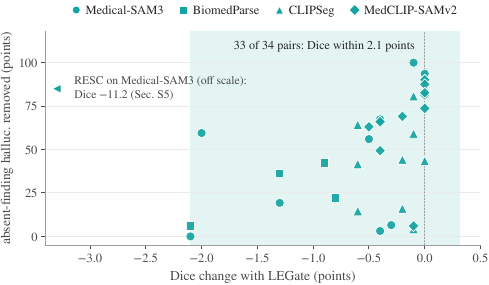}
\caption{\textbf{Hallucination removed \vs Dice change} for the 34 dataset--segmenter pairs with absent findings (\method minus no gate, run 0, values of \cref{tab:s_medsam3,tab:s_biomedparse,tab:s_clipseg,tab:s_medclipsamv2}). On 33 pairs, Dice changes by at most 2.1 points, while absent-finding hallucination falls by up to 100 points (median: 57.6). RESC on \msam (arrow at the left edge, off the axis scale) has a larger Dice change, which comes from its lower retention under the shared threshold (\cref{sec:s_retention}).}
\label{fig:s_gaincost}
\end{figure}

\paragraph{Dice.}
The gate removes hallucinations at a small cost in Dice (\cref{fig:s_gaincost}). On every dataset of every segmenter, \method changes Dice by at most 2.1 points. The one larger change, RESC on \msam, comes from its lower retention under the shared threshold (\cref{sec:s_retention}).

\begin{table}[t]
\centering\footnotesize\setlength{\tabcolsep}{1.9pt}
\caption{\textbf{Every category of absent prompt} on \msam at the operating point (gates: mean over three training runs). On breast ultrasound, \method reduces look-alike hallucination from 93.8\% to 30.0\%.}
\label{tab:s_kinds}
\begin{tabular}{@{}lccccc@{}}
\toprule
& Absent & \multicolumn{2}{c}{Look-alike} & Wrong side & Wrong mod. \\
\cmidrule(lr){3-4}
Gate on \msam & (mean) & X-ray & BUSI & X-ray & (mean) \\
\midrule
no gate & 69.3 & 100.0 & 93.8 & 97.7 & 80.6 \\
global-feature & 29.7 & 99.9 & 42.4 & 97.7 & 4.1 \\
\rowcolor{oursbg}\method & \best{21.0} & \best{96.2} & \best{30.0} & 97.7 & \best{1.1} \\
\bottomrule
\end{tabular}
\end{table}

\paragraph{Every category of absent prompt.}
\cref{tab:s_kinds} reports every category on \msam, the segmenter used in Fig.~3a,b and Tab.~5. The presence score of the gate does not depend on the segmenter, so the threshold-free results in Tab.~3 hold for any segmenter it gates.
\begin{itemize}
\item \textbf{Breast ultrasound look-alikes:} 93.8\% $\to$ 30.0\% with \method (global-feature abstention: 42.4\%).
\item \textbf{Pooled absent findings:} pooled over all 1{,}814 prompts instead of averaged over datasets, the hallucination of \msam falls from 74.9\% to 31.7\% with \method and to 45.2\% with global-feature abstention (one run), the same order as in Tab.~2.
\item \textbf{Chest X-ray look-alikes and wrong side:} the most challenging case for every gate with one shared threshold (Sec.~5.1). Without a threshold, \method ranks the true side above the wrong side in 70.2\% of the 695 pairs, compared with 65.9\% for global-feature abstention (Tab.~3, \cref{tab:s_seeds}).
\end{itemize}

\begin{table*}[t]
\centering\footnotesize\setlength{\tabcolsep}{5pt}
\caption{\textbf{Per-dataset results on \msam} at the operating point (run 0; global: global-feature abstention). \method has lower absent-finding hallucination than global-feature abstention on 7 of the 10 datasets with absent findings, the same on LiTS and Spleen, and higher on Prostate.}
\label{tab:s_medsam3}
\begin{tabular}{@{}lccccccccc@{}}
\toprule
& \multicolumn{3}{c}{Absent (\%) $\downarrow$} & \multicolumn{3}{c}{Wrong modality (\%) $\downarrow$} & \multicolumn{3}{c}{Dice} \\
\cmidrule(lr){2-4}\cmidrule(lr){5-7}\cmidrule(l){8-10}
Dataset & none & global & \method & none & global & \method & none & global & \method \\
\midrule
ChestX-Det & 100.0 & 99.2 & 93.5 & 91.5 & 21.5 & 8.8 & 22.7 & 22.7 & 22.4 \\
BraTS & 4.1 & 3.1 & 1.0 & 97.1 & 0.0 & 0.3 & 22.5 & 22.5 & 22.1 \\
Hippocampus & 100.0 & 18.3 & 6.4 & 98.5 & 0.3 & 0.0 & 16.6 & 16.6 & 16.6 \\
Prostate & 100.0 & 26.1 & 32.6 & 95.4 & 0.0 & 0.0 & 24.2 & 23.4 & 23.8 \\
Heart & 100.0 & 4.2 & 0.0 & 92.3 & 0.0 & 0.0 & 5.3 & 5.3 & 5.2 \\
LiTS & 0.0 & 0.0 & 0.0 & 72.5 & 0.0 & 0.0 & 16.5 & 14.4 & 14.4 \\
Spleen & 23.1 & 3.8 & 3.8 & 4.0 & 0.0 & 0.0 & 50.3 & 50.3 & 49.0 \\
RESC & 100.0 & 44.0 & 15.0 & 91.4 & 0.0 & 0.0 & 45.8 & 39.0 & 34.6 \\
BUSI & 71.4 & 35.7 & 11.9 & 67.0 & 1.9 & 1.0 & 67.3 & 66.0 & 65.3 \\
ISIC 2018 & 94.2 & 72.4 & 38.2 & 85.4 & 3.4 & 1.7 & 30.5 & 30.2 & 30.0 \\
Kvasir-SEG & -- & -- & -- & 91.7 & 1.3 & 1.3 & 90.5 & 90.5 & 90.5 \\
\bottomrule
\end{tabular}
\end{table*}

\begin{table*}[t]
\centering\footnotesize\setlength{\tabcolsep}{5pt}
\caption{\textbf{Per-dataset results on \bp} at the operating point (run 0; the five datasets its existence test supports). \method has lower absent-finding hallucination than global-feature abstention on all four datasets that have absent findings, and never higher wrong-modality hallucination.}
\label{tab:s_biomedparse}
\begin{tabular}{@{}lccccccccc@{}}
\toprule
& \multicolumn{3}{c}{Absent (\%) $\downarrow$} & \multicolumn{3}{c}{Wrong modality (\%) $\downarrow$} & \multicolumn{3}{c}{Dice} \\
\cmidrule(lr){2-4}\cmidrule(lr){5-7}\cmidrule(l){8-10}
Dataset & none & global & \method & none & global & \method & none & global & \method \\
\midrule
BraTS & 46.9 & 46.9 & 10.8 & 58.9 & 1.7 & 0.0 & 46.7 & 46.7 & 45.4 \\
LiTS & 24.1 & 5.0 & 2.0 & 22.9 & 3.9 & 0.0 & 46.0 & 45.3 & 45.2 \\
Spleen & 51.9 & 15.4 & 9.6 & 68.0 & 0.0 & 0.0 & 78.6 & 78.4 & 77.7 \\
RESC & 6.0 & 3.5 & 0.0 & 27.2 & 0.0 & 0.0 & 13.1 & 12.0 & 11.0 \\
Kvasir-SEG & -- & -- & -- & 99.6 & 6.6 & 0.9 & 89.0 & 89.0 & 88.7 \\
\bottomrule
\end{tabular}
\end{table*}

\begin{table*}[t]
\centering\footnotesize\setlength{\tabcolsep}{5pt}
\caption{\textbf{Per-dataset results on CLIPSeg} at the operating point (run 0). \method has lower absent-finding hallucination than global-feature abstention on 9 of the 10 datasets and the same on the other.}
\label{tab:s_clipseg}
\begin{tabular}{@{}lccccccccc@{}}
\toprule
& \multicolumn{3}{c}{Absent (\%) $\downarrow$} & \multicolumn{3}{c}{Wrong modality (\%) $\downarrow$} & \multicolumn{3}{c}{Dice} \\
\cmidrule(lr){2-4}\cmidrule(lr){5-7}\cmidrule(l){8-10}
Dataset & none & global & \method & none & global & \method & none & global & \method \\
\midrule
ChestX-Det & 64.8 & 64.0 & 60.5 & 36.6 & 14.1 & 5.3 & 8.6 & 8.6 & 8.5 \\
BraTS & 81.4 & 47.4 & 22.2 & 58.9 & 0.3 & 0.6 & 21.1 & 21.0 & 21.0 \\
Hippocampus & 88.7 & 16.8 & 6.1 & 76.6 & 0.3 & 0.0 & 14.3 & 14.3 & 14.3 \\
Prostate & 60.9 & 17.4 & 17.4 & 38.5 & 0.0 & 0.0 & 0.0 & 0.0 & 0.0 \\
Heart & 41.7 & 4.2 & 0.0 & 76.9 & 0.0 & 0.0 & 9.1 & 9.1 & 8.5 \\
LiTS & 16.1 & 4.5 & 1.5 & 9.8 & 0.0 & 0.0 & 2.7 & 2.1 & 2.1 \\
Spleen & 98.1 & 19.2 & 17.3 & 90.0 & 0.0 & 0.0 & 7.8 & 7.7 & 7.7 \\
RESC & 24.0 & 19.0 & 8.0 & 83.3 & 0.0 & 0.0 & 11.2 & 11.0 & 11.0 \\
BUSI & 73.8 & 23.8 & 9.5 & 37.9 & 0.0 & 0.0 & 27.8 & 27.7 & 27.2 \\
ISIC 2018 & 71.5 & 55.2 & 27.3 & 61.2 & 3.4 & 1.4 & 12.8 & 12.6 & 12.6 \\
Kvasir-SEG & -- & -- & -- & 20.1 & 0.0 & 0.0 & 36.5 & 36.5 & 36.5 \\
\bottomrule
\end{tabular}
\end{table*}

\begin{table*}[t]
\centering\footnotesize\setlength{\tabcolsep}{5pt}
\caption{\textbf{Per-dataset results on MedCLIP-SAMv2} at the operating point (run 0). MedCLIP-SAMv2 has no presence mechanism of its own, so the gate is its only way to return an empty mask. \method lowers its absent-finding hallucination on every dataset, by 6.0 points on ChestX-Det and by 49 to 90 points on the others.}
\label{tab:s_medclipsamv2}
\begin{tabular}{@{}lccccccccc@{}}
\toprule
& \multicolumn{3}{c}{Absent (\%) $\downarrow$} & \multicolumn{3}{c}{Wrong modality (\%) $\downarrow$} & \multicolumn{3}{c}{Dice} \\
\cmidrule(lr){2-4}\cmidrule(lr){5-7}\cmidrule(l){8-10}
Dataset & none & global & \method & none & global & \method & none & global & \method \\
\midrule
ChestX-Det & 90.8 & 90.0 & 84.8 & 96.1 & 27.5 & 8.8 & 15.7 & 15.7 & 15.6 \\
BraTS & 99.0 & 54.6 & 25.3 & 98.5 & 0.3 & 0.6 & 27.0 & 27.0 & 27.0 \\
Hippocampus & 96.6 & 17.4 & 6.4 & 97.9 & 0.3 & 0.0 & 1.0 & 1.0 & 1.0 \\
Prostate & 95.7 & 26.1 & 32.6 & 95.4 & 0.0 & 0.0 & 10.7 & 10.2 & 10.2 \\
Heart & 87.5 & 4.2 & 0.0 & 96.2 & 0.0 & 0.0 & 11.7 & 11.7 & 11.7 \\
LiTS & 88.9 & 14.1 & 7.5 & 95.4 & 0.0 & 0.0 & 5.7 & 5.6 & 5.7 \\
Spleen & 100.0 & 19.2 & 17.3 & 98.0 & 0.0 & 0.0 & 9.4 & 9.4 & 9.4 \\
RESC & 79.5 & 37.5 & 13.5 & 86.1 & 0.0 & 0.0 & 7.9 & 7.7 & 7.5 \\
BUSI & 81.0 & 35.7 & 11.9 & 72.8 & 2.9 & 1.0 & 12.9 & 12.2 & 12.7 \\
ISIC 2018 & 77.6 & 57.6 & 28.2 & 82.7 & 3.4 & 1.4 & 10.5 & 10.1 & 10.1 \\
Kvasir-SEG & -- & -- & -- & 94.3 & 1.3 & 1.3 & 24.0 & 24.0 & 24.0 \\
\bottomrule
\end{tabular}
\end{table*}

\section{Real findings kept and removed}
\label{sec:s_retention}

\begin{figure}[t]
\centering
\includegraphics[width=\linewidth]{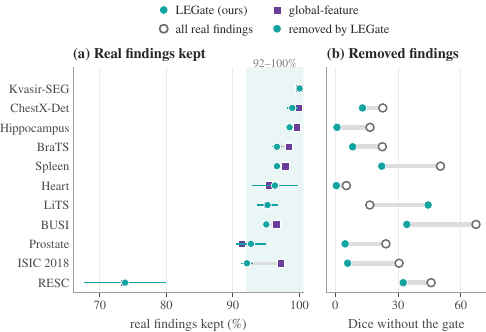}
\caption{\textbf{The gate keeps 92--100\% of real findings on 10 of 11 datasets (RESC is the exception), and the findings it removes are mostly poorly segmented.} (a) Real test findings kept on \msam by dataset (\method: mean and std over three training runs). (b) Dice of \msam without the gate on all real findings (circle) and on the findings that \method removes (dot). On 9 of the 10 datasets where \method removes findings, they are segmented worse than average. Values of \cref{tab:s_retention}.}
\label{fig:s_retention}
\end{figure}

\begin{figure*}[t]
\centering
\includegraphics{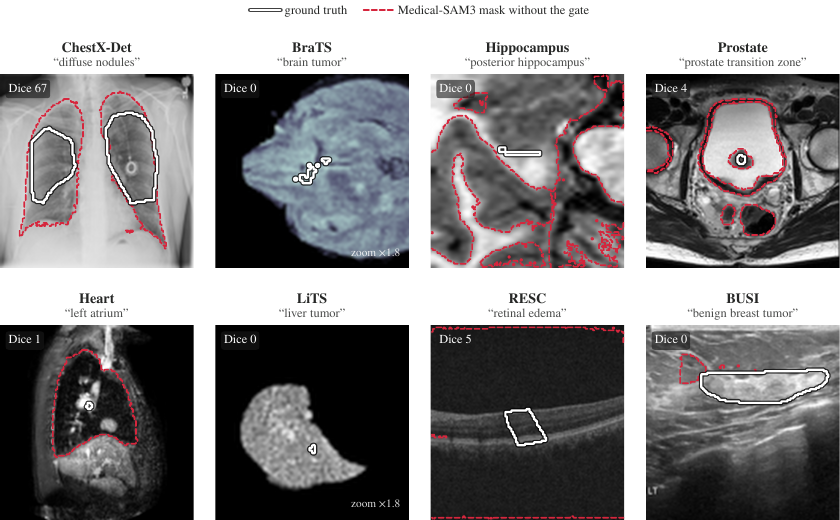}
\caption{\textbf{Real test findings that \method removes on \msam} (run 0, operating point of the paper): one random example for each of eight datasets, chosen from removed findings whose mask is visible at $128{\times}128$, without selection by appearance. White: ground truth. Dashed red: the mask of \msam without the gate, with its Dice in the corner; small findings are zoomed. Most removed findings are ones the segmenter misses, as in \cref{sec:s_retention}, where 61\% of removed findings have Dice below 0.2 without the gate.}
\label{fig:s_rejected}
\end{figure*}

\cref{tab:s_retention} and \cref{fig:s_retention} give the share of real test findings that the gate keeps in each dataset. \cref{tab:s_size} reports the same quantity by target size.
\begin{itemize}
\item \textbf{Most findings are kept.} \method keeps 92--100\% of real findings on 10 of the 11 datasets. Even in the smallest third of findings (median area 0.6\% of the image), it keeps 91.4\% (\cref{tab:s_size}).
\item \textbf{Most removed findings were poorly segmented.} Over three runs, \method removes 395 of 8{,}259 real test findings (2{,}753 per run), or 4.8\%. Of these, 61\% have Dice below 0.2 without the gate. Their mean Dice is 21.7, versus 36.2 for the findings it keeps. On 9 of the 10 datasets where \method removes findings, the removed findings have lower Dice than the dataset average (\cref{fig:s_retention}b). The exception is LiTS, where the gate keeps 95.2\% of real findings and removes only about 9 of 189 per run. \cref{fig:s_rejected} shows random examples.
\item \textbf{RESC.} With one threshold shared by all datasets, both trained gates keep 74\% of real RESC findings (73.8\% and 73.7\%), since retinal edema receives lower presence scores than the other targets (Sec.~5.1). The rate is the same for both gates, so it comes from the shared threshold, not from local evidence.
\end{itemize}

\begin{table*}[t]
\centering\footnotesize\setlength{\tabcolsep}{6pt}
\caption{\textbf{Real test findings kept on \msam} at the operating point (mean $\pm$ std over three training runs for \method; mean for global-feature abstention). The last column is the Dice of \msam without the gate on the findings that \method removes: these are mostly findings the segmenter outlines poorly. RESC is the one dataset below 92\%, equally for both gates, an effect of the shared threshold.}
\label{tab:s_retention}
\begin{tabular}{@{}lrccccc@{}}
\toprule
Dataset & Real findings & \method kept (\%) & global kept (\%) & Dice, no gate & Dice, \method & Dice of removed findings, no gate \\
\midrule
ChestX-Det & 801 & 98.9$\pm$0.8 & 99.9 & 22.7 & 22.5 & 13.0 \\
BraTS & 206 & 96.6$\pm$0.7 & 98.4 & 22.5 & 22.2 & 8.3 \\
Hippocampus & 273 & 98.5$\pm$0.3 & 99.6 & 16.6 & 16.6 & 0.8 \\
Prostate & 96 & 92.7$\pm$2.3 & 91.3 & 24.2 & 23.8 & 4.7 \\
Heart & 36 & 96.3$\pm$3.5 & 95.4 & 5.3 & 5.3 & 0.5 \\
LiTS & 189 & 95.2$\pm$1.6 & 95.1 & 16.5 & 14.6 & 44.4 \\
Spleen & 78 & 96.6$\pm$0.6 & 97.9 & 50.3 & 49.4 & 22.2 \\
RESC & 200 & 73.8$\pm$6.2 & 73.7 & 45.8 & 37.2 & 32.5 \\
BUSI & 192 & 95.0$\pm$0.6 & 96.5 & 67.3 & 65.6 & 34.2 \\
ISIC 2018 & 382 & 92.1$\pm$0.9 & 97.2 & 30.5 & 30.0 & 5.9 \\
Kvasir-SEG & 300 & 100.0$\pm$0.0 & 100.0 & 90.5 & 90.5 & -- \\
\bottomrule
\end{tabular}
\end{table*}

\begin{table}[t]
\centering\footnotesize\setlength{\tabcolsep}{4pt}
\caption{\textbf{Real findings kept by target size} (thirds of the mask area within each dataset with at least 30 present test prompts, pooled over datasets and three training runs; 95\% intervals).}
\label{tab:s_size}
\fitwidth{%
\begin{tabular}{@{}lccc@{}}
\toprule
Kept (\%) & small & medium & large \\
\midrule
median area (\%) & 0.6 & 3.2 & 10.7 \\
\method & 91.4 [89.4, 93.0] & 96.8 [95.5, 97.8] & 97.5 [96.3, 98.3] \\
global-feature & 94.4 [92.7, 95.7] & 97.3 [96.1, 98.2] & 97.9 [96.7, 98.6] \\
\bottomrule
\end{tabular}}
\end{table}

\section{Where whole-image scores fall short}
\label{sec:s_why}

\begin{figure*}[t]
\centering
\includegraphics[width=\linewidth]{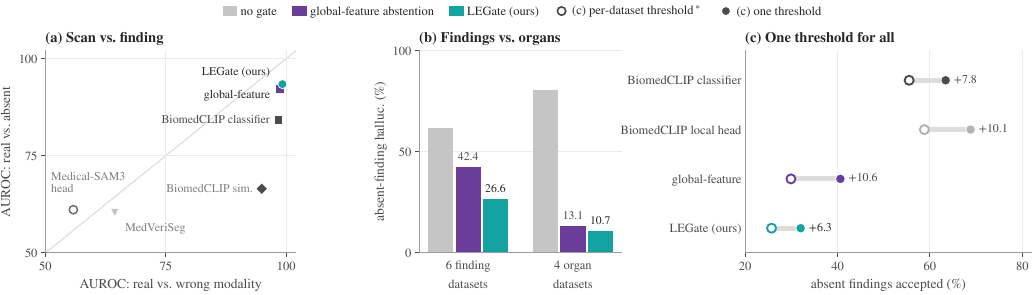}
\caption{\textbf{Local, prompt-conditioned evidence detects the finding, not just the scan.} (a) AUROC of real findings against wrong-modality prompts ($x$) and against absent findings ($y$), from Tab.~3; the vertical distance below the diagonal shows how much better a score recognizes the scan type than the finding. (b) Absent-finding hallucination of \msam on the six finding and lesion datasets and on the four organ datasets (one training run; Sec.~5.2). (c) Absent findings accepted at 95\% kept, with one threshold for all prompts (filled) and with a per-dataset oracle threshold (open); the label is the cost of sharing one threshold (\cref{tab:s_calib}).}
\label{fig:s_where}
\end{figure*}

\paragraph{Scan \vs finding.}
\cref{fig:s_where}a plots the two AUROC columns in Tab.~3 against each other. The classifier on the global BiomedCLIP embedding separates real findings from wrong-modality prompts very well (98.3). It separates real findings from absent findings much less well (84.2), a gap of 14.1 points. Among the scores that recognize the scan type (AUROC above 90 on wrong-modality prompts), \method has the smallest gap (99.2 \vs 93.4) and the highest AUROC on both.

\paragraph{Findings, not organs.}
\cref{fig:s_where}b averages \cref{tab:s_medsam3} over the six finding and lesion datasets (ChestX-Det, BraTS, LiTS, RESC, BUSI, ISIC 2018) and the four organ datasets (Hippocampus, Prostate, Heart, Spleen). On findings, \method reduces the absent-finding hallucination of \msam from 61.6\% to 26.6\%, compared with 42.4\% for global-feature abstention. On organs, where an absent prompt names an organ outside the slice, both gates are low (10.7\% and 13.1\%). The advantage of \method therefore comes from findings (Sec.~5.2).

\begin{table}[t]
\centering\footnotesize\setlength{\tabcolsep}{2.2pt}
\caption{\textbf{One threshold for all prompts}, for every presence score. Absent findings accepted (\%, mean over datasets, one training run) when 95\% of real findings are kept. One thr.: one threshold set on calibration data, as in the paper. Per dataset: one threshold per dataset, set on the test data. Cost: the difference between the two. After mask: absent-finding hallucination of \msam with the per-dataset threshold, \ie after the segmenter's mask is applied (Sec.~5.2). $^\ast$Oracle reference that uses test labels. --: not computed.}
\label{tab:s_calib}
\begin{tabular}{@{}lcccc@{}}
\toprule
& \multicolumn{3}{c}{Presence score only} & \\
\cmidrule(lr){2-4}
Presence score & one thr. & per dataset$^\ast$ & cost & after mask$^\ast$ \\
\midrule
\msam own & 82.3 & 80.6 & 1.7 & -- \\
BiomedCLIP & 84.6 & 78.9 & 5.8 & -- \\
BiomedCLIP classifier (global) & 63.4 & 55.5 & 7.8 & 40.4 \\
BiomedCLIP local head & 68.8 & 58.8 & 10.1 & -- \\
global-feature & 40.6 & 29.9 & 10.6 & 26.7 \\
\rowcolor{oursbg}\method & \best{32.0} & \best{25.7} & 6.3 & \best{23.0} \\
\bottomrule
\end{tabular}
\end{table}

\paragraph{One threshold for all prompts.}
\cref{tab:s_calib} adds the segmenters' own scores and training-free scores to Tab.~4. With a separate threshold per dataset, set on the test data so that every gate keeps exactly 95\% of each dataset's real findings, \method accepts the fewest absent findings among all presence scores (25.7\% \vs 29.9\% for global-feature abstention). This also holds after the segmenter's mask is applied (last column of \cref{tab:s_calib}): at equal recall in every dataset, \msam with \method hallucinates on 23.0\% of absent findings, compared with 26.7\% with global-feature abstention and 40.4\% with the BiomedCLIP classifier. Sharing one threshold costs \method the least among the trained gates (6.3 points, \vs 7.8--10.6), so its scores are most comparable across prompts. The untrained scores have a small cost because they accept 79--85\% of absent findings with either threshold.

\section{Design choices and robustness}
\label{sec:s_design}

\begin{table*}[t]
\centering\footnotesize\setlength{\tabcolsep}{4pt}
\caption{\textbf{Controls for the gain of \method over global-feature abstention.} Each row names a possible alternative explanation of the gain, the control in the paper or this supplement that tests it, and the result.}
\label{tab:s_controls}
\begin{tabular}{@{}>{\raggedright\arraybackslash}p{3.7cm}>{\raggedright\arraybackslash}p{5.6cm}>{\raggedright\arraybackslash}p{4.9cm}l@{}}
\toprule
Alternative explanation & Control & Result (global-feature \vs \method) & Where \\
\midrule
more training data or a better loss & same encoder, data, prompts, negatives, loss and budget; only $\nu$ differs & 30.7\% \vs 20.2\% absent (\msam) & Tab.~5, \cref{tab:s_gates} \\
rejecting more real findings & the same share of real findings kept in every dataset (oracle) & 29.9\% \vs 25.7\% accepted; after the mask 26.7\% \vs 23.0\% & \cref{tab:s_calib} \\
rejecting more real findings at new sites & matched retention at 85, 90, 95\% & 6.7, 11.3, 20.8\% \vs 1.8, 4.5, 10.4\% wrong modality & \cref{tab:s_matched} \\
a favorable training run & three runs, four segmenters & lower in all 12 segmenter--run pairs & \cref{tab:s_seeds} \\
test-set sampling & bootstrap over images and over patients & every 95\% interval excludes zero & \cref{tab:s_boot} \\
the 0.5\% hallucination cutoff & cutoffs from any pixel to 2\% & gap of 7.8--9.0 points at every cutoff & \cref{tab:s_area} \\
a few datasets & every dataset of every segmenter & at or below on 32 of 34 pairs & \cref{fig:s_perdataset} \\
easy organ prompts & finding \vs organ datasets & 42.4\% \vs 26.6\% on findings & \cref{fig:s_where} \\
label errors & audit of every absent label; expert review of 100 prompts & 0 errors in 1{,}051 MSD and ISIC labels; 100 of 100 confirmed & \cref{tab:s_audit} \\
\bottomrule
\end{tabular}
\end{table*}

\cref{tab:s_controls} collects the controls for the paper's central comparison, \method against global-feature abstention, which shares its encoder, data and loss. The rest of this section gives the details.

\begin{table*}[t]
\centering\footnotesize\setlength{\tabcolsep}{6pt}
\caption{\textbf{Every gate evaluated on \msam} (run 0, mean over datasets). The rows of Tab.~5 are repeated for reference. Every gate keeps at least 95\% of real calibration findings, except the reference row with MedVeriSeg's own published thresholds, which rejects 95\% of real chest X-ray findings. AUROC columns are run 0 (Tab.~3 reports the mean of three runs; \cref{tab:s_seeds} gives all runs); look-alike: chest X-ray. --: not computed.}
\label{tab:s_all}
\begin{tabular}{@{}lcccccc@{}}
\toprule
Gate on \msam & Dice & $\Delta$ & Absent (\%) $\downarrow$ & Wr.\ mod.\ (\%) $\downarrow$ & AUROC absent & AUROC look-alike \\
\midrule
none & 35.7 & -- & 69.3 & 80.6 & -- & -- \\
\midrule
\multicolumn{7}{@{}l}{\textit{segmenter's own}} \\
own presence head & 35.2 & $-$0.4 & 69.3 & 80.6 & 61.1 & 46.1 \\
\midrule
\multicolumn{7}{@{}l}{\textit{training-free}} \\
BiomedCLIP similarity & 33.8 & $-$1.9 & 59.5 & 14.1 & 66.5 & 65.0 \\
steerable encoder, peak logit & 35.1 & $-$0.6 & 65.4 & 76.3 & 54.1 & 40.9 \\
steering difference & 33.2 & $-$2.5 & 65.4 & 77.7 & -- & -- \\
MedVeriSeg & 34.9 & $-$0.8 & 59.7 & 71.6 & 60.3 & 51.0 \\
MedVeriSeg, published thresholds & 31.0 & $-$4.6 & 41.3 & 54.2 & -- & -- \\
\midrule
\multicolumn{7}{@{}l}{\textit{frozen BiomedCLIP, trained heads (Tab.~5)}} \\
classifier on global embedding & 34.5 & $-$1.1 & 37.3 & 2.7 & 84.2 & 65.9 \\
local head on patch tokens & 34.1 & $-$1.5 & 43.0 & 1.7 & -- & -- \\
\midrule
\multicolumn{7}{@{}l}{\textit{text-steerable encoder, trained}} \\
no null slot (localize only) & 33.2 & $-$2.5 & 58.0 & 53.9 & -- & -- \\
late fusion & 35.3 & $-$0.4 & 46.1 & 68.9 & -- & -- \\
steering-difference head & 34.9 & $-$0.7 & 30.5 & 3.6 & -- & -- \\
global-feature abstention & 34.6 & $-$1.0 & 30.7 & 2.6 & 92.4 & 72.9 \\
global-feature abstention + $\mathcal{L}_{\text{cf}}$ & 34.1 & $-$1.6 & 29.1 & 5.6 & -- & -- \\
\rowcolor{oursbg}\method & 34.0 & $-$1.6 & 20.2 & 1.2 & \best{93.3} & \best{73.0} \\
\method + $\mathcal{L}_{\text{cf}}$ & 34.3 & $-$1.3 & \best{20.0} & 1.7 & 92.6 & 70.0 \\
\method + descriptions & 33.9 & $-$1.8 & 22.4 & \best{0.6} & 92.7 & 72.6 \\
\bottomrule
\end{tabular}
\end{table*}

\begin{figure}[t]
\centering
\includegraphics[width=\linewidth]{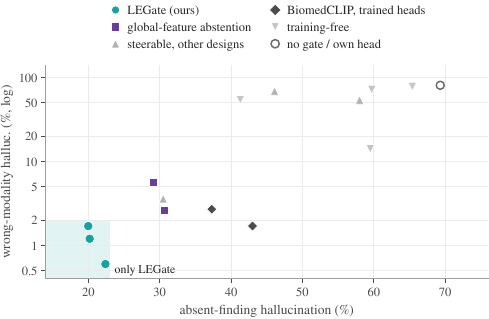}
\caption{\textbf{Every gate on \msam} (run 0). Each marker is one row of \cref{tab:s_all}: absent-finding hallucination against wrong-modality hallucination (log scale). The three versions of \method (with $\mathcal{L}_{\text{cf}}$, with descriptions, plain) are the only gates below 23\% on absent findings and 2\% on wrong-modality prompts.}
\label{fig:s_gatemap}
\end{figure}

\paragraph{Every gate on \msam.}
\cref{tab:s_all} lists every gate we evaluated on \msam. It includes the rows of Tab.~5 and the variants named in Sec.~5.3. \cref{fig:s_gatemap} places each gate by its two hallucination rates: only the three versions of \method reach the lower-left corner. The training-free signals of the off-the-shelf steerable encoder give little benefit on their own (65.4\% \vs 69.3\% without a gate). The gain appears only after we train the encoder with the null slot and the clinical negatives. As a reference, MedVeriSeg with its own published thresholds reaches 41.3\%, but at that setting it rejects 95\% of real chest X-ray findings. A learned head on the steering difference (30.5\%) and global-feature abstention with the ranking term (29.1\%) both remain 9--10 points above \method (20.2\%). Neither closes the gap of the prompt-only threshold (Sec.~5.3). The two optional additions of Sec.~4 keep \method at the same level. The counterfactual ranking term gives 20.0\% (\vs 20.2\%) and reduces \bp's hallucination from 5.6\% to 3.3\%. Descriptions give 22.4\% with the lowest wrong-modality hallucination of all gates (0.6\%), and they add to the gain when the gate meets a new target type (\cref{sec:s_new}).

\begin{figure*}[t]
\centering
\includegraphics[width=\linewidth]{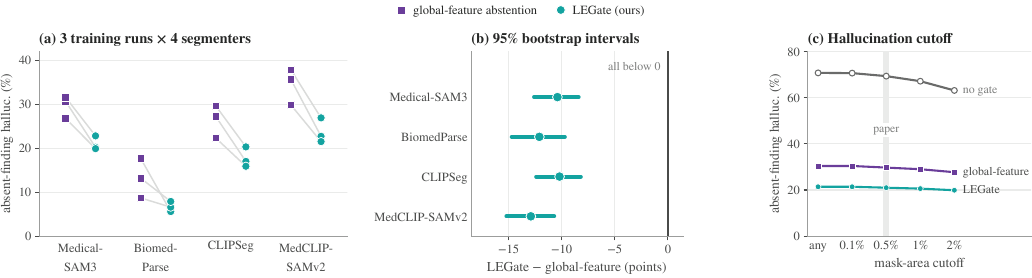}
\caption{\textbf{The gain holds across training runs, resampling and hallucination cutoffs.} (a) Absent-finding hallucination of global-feature abstention and \method for every segmenter and training run; each line joins the two gates of one run, and \method is lower in all 12 pairs (\cref{tab:s_seeds}). (b) 95\% bootstrap intervals of the reduction by \method relative to global-feature abstention; every interval excludes zero (\cref{tab:s_boot}). (c) Absent-finding hallucination of \msam when a mask counts as a hallucination from any pixel up to 2\% of the image; the gap between \method and global-feature abstention stays at 7.8--9.0 points (\cref{tab:s_area}).}
\label{fig:s_robust}
\end{figure*}

\paragraph{Training runs.}
\cref{tab:s_seeds} reports both trained steerable gates across three training runs. \method has lower absent-finding hallucination than global-feature abstention in all twelve segmenter--run pairs (\cref{fig:s_robust}a), with a smaller spread across runs on every segmenter. Its separation of real from absent findings (93.4$\pm$0.1 AUROC), its separation of real findings from wrong-modality prompts (99.2$\pm$0.3) and its preference for the true side (70.2$\pm$1.0\%) are stable.

\paragraph{Resampling.}
\cref{tab:s_boot} gives bootstrap intervals over test images for run 0. On every segmenter, the interval of the reduction excludes zero for absent findings and for wrong-modality prompts (\cref{fig:s_robust}b). Slices from one volume are correlated, so we also resample \emph{patients} instead of images within each dataset (2{,}000 resamples, \msam). The reduction of absent-finding hallucination by \method relative to global-feature abstention is 10.4 points with the 95\% interval [8.5, 12.5], the same as with images ([8.4, 12.6]).

\paragraph{Hallucination cutoff.}
The paper counts a mask as a hallucination when it covers at least 0.5\% of the image. \cref{tab:s_area} varies this cutoff from any non-empty mask to 2\% of the image: the hallucination of both trained gates changes by at most 2.7 points, and the gap between \method and global-feature abstention stays between 7.8 and 9.0 points (\cref{fig:s_robust}c). The conclusions do not depend on the cutoff.

\begin{table}[t]
\centering\footnotesize\setlength{\tabcolsep}{3.2pt}
\caption{\textbf{Three training runs} of the two trained steerable gates. Upper part: hallucination on absent findings (\%) for each segmenter; lower part: threshold-free scores (AUROC; wrong side: \% of the 695 chest X-ray pairs in which the true-side prompt outscores the wrong-side prompt). Run 0 is the run reported wherever the paper gives one run.}
\label{tab:s_seeds}
\begin{tabular}{@{}llcccc@{}}
\toprule
Segmenter & Gate & run 0 & run 1 & run 2 & mean $\pm$ std \\
\midrule
\msam & global & 30.7 & 26.8 & 31.6 & 29.7 $\pm$ 2.6 \\
 & \method & 20.2 & 19.9 & 22.8 & \best{21.0} $\pm$ 1.6 \\
\midrule
\bp & global & 17.7 & 8.7 & 13.2 & 13.2 $\pm$ 4.5 \\
 & \method & 5.6 & 6.6 & 7.9 & \best{6.7} $\pm$ 1.1 \\
\midrule
CLIPSeg & global & 27.2 & 22.3 & 29.6 & 26.3 $\pm$ 3.7 \\
 & \method & 17.0 & 15.9 & 20.3 & \best{17.7} $\pm$ 2.3 \\
\midrule
MedCLIP-SAMv2 & global & 35.6 & 29.8 & 37.8 & 34.4 $\pm$ 4.1 \\
 & \method & 22.7 & 21.5 & 26.9 & \best{23.7} $\pm$ 2.8 \\
\midrule
AUROC absent & global & 92.4 & 91.9 & 92.2 & 92.2 $\pm$ 0.3 \\
 & \method & 93.3 & 93.3 & 93.5 & \best{93.4} $\pm$ 0.1 \\
AUROC look-alike & global & 72.9 & 71.7 & 71.8 & \best{72.1} $\pm$ 0.6 \\
 & \method & 73.0 & 70.5 & 70.4 & 71.3 $\pm$ 1.4 \\
AUROC wr.\ mod. & global & 98.8 & 98.5 & 98.8 & 98.7 $\pm$ 0.2 \\
 & \method & 99.2 & 99.0 & 99.5 & \best{99.2} $\pm$ 0.3 \\
Wr.\ side paired & global & 66.0 & 64.6 & 66.9 & 65.9 $\pm$ 1.2 \\
 & \method & 69.4 & 69.9 & 71.4 & \best{70.2} $\pm$ 1.0 \\
\bottomrule
\end{tabular}
\end{table}

\begin{table}[t]
\centering\footnotesize\setlength{\tabcolsep}{2.4pt}
\caption{\textbf{95\% bootstrap intervals} (2{,}000 resamples of test images within each dataset; thresholds fixed from the calibration split; run 0). $\Delta$: \method minus global-feature abstention, in points; every interval excludes zero.}
\label{tab:s_boot}
\fitwidth{%
\begin{tabular}{@{}lccc@{}}
\toprule
Segmenter & \method absent (\%) & $\Delta$ absent & $\Delta$ wr.\ mod. \\
\midrule
\msam & 20.2 [18.4, 22.3] & $-$10.4 [$-$12.6, $-$8.4] & $-$1.4 [$-$2.0, $-$0.9] \\
\bp & 5.6 [3.5, 8.1] & $-$12.1 [$-$14.7, $-$9.7] & $-$2.3 [$-$3.2, $-$1.4] \\
CLIPSeg & 17.0 [15.1, 19.1] & $-$10.2 [$-$12.4, $-$8.2] & $-$1.0 [$-$1.3, $-$0.6] \\
MedCLIP-SAMv2 & 22.7 [20.5, 25.1] & $-$12.9 [$-$15.2, $-$10.7] & $-$2.1 [$-$2.6, $-$1.5] \\
\bottomrule
\end{tabular}}
\end{table}

\begin{table}[t]
\centering\footnotesize\setlength{\tabcolsep}{2.6pt}
\caption{\textbf{Hallucination cutoff.} Hallucination (\%) of \msam when a mask counts as a hallucination above different area cutoffs (mean over datasets; gates: mean of three training runs).}
\label{tab:s_area}
\begin{tabular}{@{}lcccccc@{}}
\toprule
& \multicolumn{3}{c}{Absent findings} & \multicolumn{3}{c}{Wrong modality} \\
\cmidrule(lr){2-4}\cmidrule(l){5-7}
Mask area cutoff & none & global & \method & none & global & \method \\
\midrule
any & 70.7 & 30.4 & 21.4 & 83.1 & 4.2 & 1.1 \\
0.1\% & 70.6 & 30.4 & 21.4 & 82.6 & 4.2 & 1.1 \\
0.5\% (paper) & 69.3 & 29.7 & 21.0 & 80.6 & 4.1 & 1.1 \\
1\% & 67.1 & 29.0 & 20.6 & 78.8 & 4.1 & 1.1 \\
2\% & 63.1 & 27.7 & 19.9 & 75.6 & 4.0 & 1.1 \\
\bottomrule
\end{tabular}
\end{table}

\section{External datasets}
\label{sec:s_external}

\paragraph{Data.}
BUS-BRA (breast ultrasound, 600 of its 1{,}064 patients), OCT2017 (retinal OCT) and RSNA Pneumonia (chest X-ray) are never used to train any gate, except in the adaptation experiment below. Each image is paired with prompts for its own target (present when annotated) and with wrong-modality prompts from the \bench datasets, under the body-region rule of \cref{sec:s_bench}. The segmenter's mask threshold is taken from the matching \bench dataset, so the masks use no labels from the site and every gate filters the same masks.

\paragraph{RSNA and ChestX-Det.}
Both take their images from the NIH chest X-ray collection. We compared every RSNA image with every ChestX-Det image after resizing both to $32{\times}32$ pixels, then removed the 48 RSNA images that also appear in ChestX-Det. RSNA is used only in this external evaluation. The external gain also holds on the other two sites alone: compared with the segmenter's own presence head, \method lowers wrong-modality hallucination from 65.8\% to 6.7\% on BUS-BRA and from 40.3\% to 6.4\% on OCT2017 (Tab.~6).

\paragraph{Protocols.}
At each site, we reset the gate threshold to keep 95\% of the real findings among 20 randomly drawn images that contain the target, and we compute results on the other images. \cref{tab:s_extproto} maps each analysis to its protocol; Tab.~6 of the paper is its first row.
\begin{itemize}
\item \emph{Wrong-modality prompts} (Tab.~6): all images of the site, mean of 5 draws.
\item \emph{Same-modality absent findings} (\cref{tab:s_ext_same,tab:s_ext_calsize}): the images left after setting aside 32 adaptation images from separate patients, mean of 20 draws.
\item \emph{Matched retention} (\cref{tab:s_matched}): the same two pools, with the threshold set on the evaluated findings.
\end{itemize}

\begin{table}[t]
\centering\footnotesize\setlength{\tabcolsep}{2.2pt}
\caption{\textbf{External protocols.} Threshold: how the gate threshold is set at the site; results are on the images not used for it.}
\label{tab:s_extproto}
\fitwidth{%
\begin{tabular}{@{}lllc@{}}
\toprule
Analysis & Absent prompts & Threshold & Draws \\
\midrule
Tab.~6 & wrong modality & 95\% of 20 site images & 5 \\
\cref{tab:s_ext_same} & same modality & 95\% of 20 site images & 20 \\
\cref{tab:s_ext_calsize} & same modality & 95\% of $n\in\{20,50,100\}$ images & 20 \\
\cref{tab:s_matched} & both & matched retention (oracle) & -- \\
\bottomrule
\end{tabular}}
\end{table}

\begin{table*}[t]
\centering\footnotesize\setlength{\tabcolsep}{5pt}
\caption{\textbf{Same-modality absent findings at the external datasets}: absent findings of the site's own target on the same type of scan (\msam masks; without a gate \msam hallucinates on 95--100\% of them). AUROC: real findings against these absent prompts. Kept / halluc.: the gate threshold keeps 95\% of 20 real findings drawn from the site; mean of 20 draws, evaluated on the remaining images. Adapted: the gate is fine-tuned for 2{,}000 steps on 32 labeled site images (16 with and 16 without the finding; BUS-BRA: 16 benign and 16 malignant) from separate patients; adaptation images are excluded from evaluation for every gate.}
\label{tab:s_ext_same}
\begin{tabular}{@{}lcccccc@{}}
\toprule
& \multicolumn{2}{c}{BUS-BRA (benign vs.\ malignant)} & \multicolumn{2}{c}{OCT2017 (edema vs.\ normal, drusen)} & \multicolumn{2}{c}{RSNA (consolidation on Normal)} \\
\cmidrule(lr){2-3}\cmidrule(lr){4-5}\cmidrule(l){6-7}
Presence score & AUROC & kept / halluc. & AUROC & kept / halluc. & AUROC & kept / halluc. \\
\midrule
\msam own & 50.0 & 90.7 / 89.9 & 92.9 & 91.9 / 31.7 & 25.2 & 93.2 / 99.3 \\
BiomedCLIP patch sim. & 49.3 & 87.1 / 83.6 & 31.2 & 89.7 / 97.1 & 73.1 & 90.4 / 76.7 \\
MedVeriSeg scoring & 51.3 & 92.8 / 88.4 & 97.6 & 91.2 / 10.5 & 64.6 & 90.5 / 83.8 \\
global-feature & 78.9 & 91.9 / 66.8 & 76.7 & 91.9 / 83.8 & 93.6 & 89.0 / 25.0 \\
\method & 73.6 & 88.5 / 62.0 & 77.3 & 89.6 / 74.2 & 92.5 & 88.1 / 27.0 \\
\midrule
global-feature, adapted (32 images) & 80.6 & 89.1 / 55.3 & 94.4 & 88.6 / 18.7 & 93.1 & 89.3 / 27.4 \\
\method, adapted (32 images) & 75.1 & 89.1 / 59.3 & 91.2 & 88.5 / 28.3 & 92.8 & 88.9 / 26.3 \\
\bottomrule
\end{tabular}
\end{table*}

\paragraph{Same-modality absent findings.}
\cref{tab:s_ext_same} tests absent findings of each site's own target on the same type of scan:
\begin{itemize}
\item \textbf{BUS-BRA:} the prompt for the other tumor type;
\item \textbf{OCT2017:} the edema prompt on normal and drusen retinas;
\item \textbf{RSNA:} ``consolidation'' on images labeled Normal.
\end{itemize}
Without a gate, \msam hallucinates on 95--100\% of these prompts. The two trained gates are the only presence scores with an AUROC above 70 at all three sites; every segmenter-own and training-free score falls to about 50 or below on at least one site. On these prompts the two trained gates are close, as stated in Sec.~5.4; the external advantage of \method is on wrong-modality prompts (Tab.~6). At a new site the scores shift, and a few labeled images from the site fix much of this. Fine-tuning \method on 32 labeled site images raises its AUROC on OCT2017 from 77.3 to 91.2 and reduces hallucination from 74.2\% to 28.3\% (Sec.~5.4).

\begin{figure}[t]
\centering
\includegraphics[width=\linewidth]{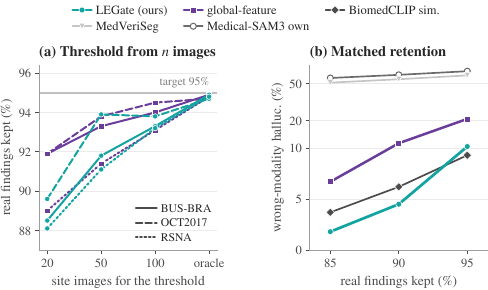}
\caption{\textbf{External datasets.} (a) Real findings kept when the threshold is set from $n$ site images (mean of 20 draws): retention approaches the 95\% target as $n$ grows, so the shortfall of Tab.~6 comes from estimating the threshold on 20 images (\cref{tab:s_ext_calsize}). (b) Wrong-modality hallucination of \msam when every gate keeps exactly the same share of each site's real findings (mean over the three sites): \method is lowest at 85\% and 90\% and at most half of global-feature abstention at every level (\cref{tab:s_matched}).}
\label{fig:s_external}
\end{figure}

\paragraph{Threshold from 20 images.}
In Tab.~6 every gate keeps fewer than 95\% of real findings. \cref{tab:s_ext_calsize} and \cref{fig:s_external}a show that retention approaches 95\% when the threshold is set from more site images, for both trained gates at all three sites, so the shortfall comes from estimating the threshold on 20 images.

\paragraph{Matched retention.}
This analysis uses test labels and serves only to separate retention from score quality. \cref{tab:s_matched} sets every gate's threshold so that it keeps exactly the same share of each site's real findings. On wrong-modality prompts, \method hallucinates at most half as often as global-feature abstention at every level (1.8, 4.5 and 10.4\% \vs 6.7, 11.3 and 20.8\%). It is the lowest of all gates when 85\% or 90\% of real findings are kept (\cref{fig:s_external}b). Its advantage in Tab.~6 therefore does not come from rejecting more real findings. On same-modality absent findings, the two trained gates are close, and at 85\% and 90\% retention both are lower than every other score.

\begin{table}[t]
\centering\footnotesize\setlength{\tabcolsep}{3.5pt}
\caption{\textbf{Threshold from $n$ site images.} Real findings kept (\%) at external sites when the threshold keeps 95\% of $n$ real findings drawn from the site (mean of 20 draws; same-modality pool of \cref{tab:s_ext_same}). Oracle: threshold set on the evaluated findings themselves.}
\label{tab:s_ext_calsize}
\begin{tabular}{@{}llcccc@{}}
\toprule
& & \multicolumn{3}{c}{site images for the threshold} & \\
\cmidrule(lr){3-5}
Gate & Site & 20 & 50 & 100 & oracle \\
\midrule
global-feature & BUS-BRA & 91.9 & 93.3 & 94.0 & 94.9 \\
global-feature & OCT2017 & 91.9 & 93.8 & 94.5 & 94.7 \\
global-feature & RSNA & 89.0 & 91.4 & 93.1 & 94.8 \\
\method & BUS-BRA & 88.5 & 91.8 & 93.3 & 94.9 \\
\method & OCT2017 & 89.6 & 93.9 & 93.8 & 94.7 \\
\method & RSNA & 88.1 & 91.1 & 93.2 & 94.8 \\
\bottomrule
\end{tabular}
\end{table}

\begin{table}[t]
\centering\footnotesize\setlength{\tabcolsep}{2.4pt}
\caption{\textbf{External datasets at matched retention}: every gate's threshold is set so that it keeps exactly the given share of the site's real findings (an analysis that uses test labels). Hallucination of \msam (\%), mean over BUS-BRA, OCT2017 and RSNA; without a gate: 86.5 (wrong modality) and 98.3 (same modality). Bold: lowest in each column.}
\label{tab:s_matched}
\begin{tabular}{@{}lcccccc@{}}
\toprule
& \multicolumn{3}{c}{Wrong modality} & \multicolumn{3}{c}{Same-modality absent} \\
\cmidrule(lr){2-4}\cmidrule(l){5-7}
Real findings kept & 85\% & 90\% & 95\% & 85\% & 90\% & 95\% \\
\midrule
\msam own & 58.1 & 62.9 & 68.9 & 64.3 & 70.6 & 75.5 \\
BiomedCLIP patch sim. & 3.7 & 6.2 & \best{9.3} & 79.6 & 85.5 & 92.0 \\
MedVeriSeg scoring & 51.7 & 56.3 & 62.0 & 52.1 & 57.1 & \best{66.2} \\
global-feature & 6.7 & 11.3 & 20.8 & \best{42.1} & \best{53.7} & 67.4 \\
\rowcolor{oursbg}\method & \best{1.8} & \best{4.5} & 10.4 & 43.9 & 54.4 & \best{66.2} \\
\bottomrule
\end{tabular}
\end{table}

\section{Adding a new target type}
\label{sec:s_new}

The gate covers the target types it was trained on (Sec.~6). To measure what a new target type needs, we split eight datasets into two folds (A: BraTS, BUSI, Kvasir-SEG, Spleen; B: RESC, ISIC 2018, Heart, LiTS). For each fold, we train the gate on the remaining datasets and evaluate it on the held-out ones with \msam. To adapt the gate, we continue training the fold model for 2{,}000 steps (learning rates $10^{-5}$ and $10^{-4}$). The data are its own training data plus, for each new dataset, 16 or 64 labeled images that contain the target and as many that do not.

\begin{figure}[t]
\centering
\includegraphics[width=\linewidth]{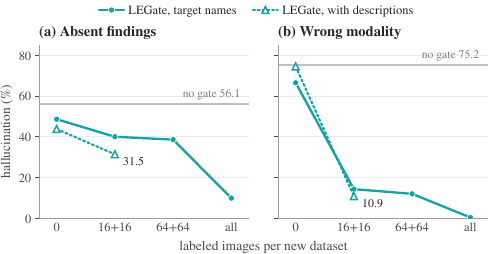}
\caption{\textbf{A few labeled images give a large gain for a new target type.} Hallucination of \msam on the eight held-out datasets versus the number of labeled images per new dataset (with + without the target), with target names and with descriptions; ``all'': the gate trained on the full dataset (\cref{tab:s_new}). With 16 positive and 16 negative images per new dataset (descriptions), wrong-modality hallucination falls from 75.2\% to 10.9\%.}
\label{fig:s_newdata}
\end{figure}

\cref{tab:s_new} and \cref{fig:s_newdata} show that a new target type needs labeled images, as stated in Sec.~6. They also show that a few images go a long way. Sixteen positive and sixteen negative images per new dataset reduce wrong-modality hallucination from 75.2\% to 10.9\% and absent-finding hallucination from 56.1\% to 31.5\% (with descriptions), at a Dice of 39.9 (41.1 without a gate). Training on the full dataset reaches 10.0\% on absent findings and 0.5\% on wrong-modality prompts. With descriptions, \method reaches 31.5\%, the lowest absent-finding hallucination of all adapted gates. Descriptions also help without examples (48.7\% $\to$ 43.9\%).

\begin{table}[t]
\centering\footnotesize\setlength{\tabcolsep}{2.6pt}
\caption{\textbf{Adding a target type the gate has never seen} (mean over the 8 held-out datasets of two folds). Zero-shot: the fold model trained on the other datasets; 16 / 64 images: that model adapted with 16 (64) labeled images that contain the target and 16 (64) that do not, per new dataset; last row: the gate trained on all datasets, for reference.}
\label{tab:s_new}
\begin{tabular}{@{}lccc@{}}
\toprule
Gate on \msam & Absent (\%) & Wr.\ mod.\ (\%) & Dice \\
\midrule
no gate & 56.1 & 75.2 & 41.1 \\
\method, zero-shot (names) & 48.7 & 66.6 & 33.3 \\
\method, zero-shot (descriptions) & 43.9 & 74.6 & 39.7 \\
\midrule
global-feature, 16 images (names) & 34.9 & 15.9 & 40.4 \\
\method, 16 images (names) & 40.1 & 14.4 & 39.8 \\
\method, 16 images (descriptions) & 31.5 & 10.9 & 39.9 \\
\midrule
global-feature, 64 images (names) & 34.2 & 6.1 & 40.8 \\
\method, 64 images (names) & 38.7 & 12.1 & 40.9 \\
\midrule
\method, trained on the dataset (names) & 10.0 & 0.5 & 38.9 \\
\bottomrule
\end{tabular}
\end{table}

\section{Inference cost}
\label{sec:s_cost}
\begin{figure}[t]
\centering
\includegraphics[width=\linewidth]{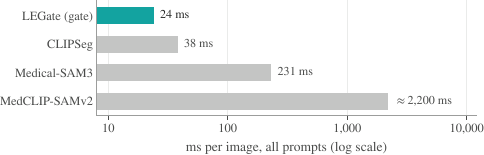}
\caption{\textbf{Inference time} per image with all of its prompts (\cref{tab:s_time}, log scale). The gate takes 24\,ms, less than each segmenter we timed.}
\label{fig:s_cost}
\end{figure}

\cref{tab:s_time} and \cref{fig:s_cost} report measured inference cost. The gate needs 24\,ms per image with all its prompts, one tenth of \msam and about 1\% of MedCLIP-SAMv2. We did not measure MedVeriSeg's end-to-end latency, which also includes language-model prefill and decoding during agent-based verification~\cite{shokoufa2026multilevel}.

 For a fixed finding list, the prompt embeddings can be computed once, and rejected prompts need not reach the segmenter. This early rejection follows the principle of visual detection cascades~\cite{viola2001rapid}. Language-model cascades similarly reserve more expensive models for selected inputs~\cite{chen2023frugalgpt,abdollahi2026hdlforge}.

\begin{table}[t]
\centering\footnotesize\setlength{\tabcolsep}{4pt}
\caption{\textbf{Inference cost} on one RTX 5080 (79 test images, all of their prompts batched per image, after warm-up). ms / image--prompt: total time divided by the number of image--prompt pairs (about 2.4 prompts per image in this run). MedCLIP-SAMv2: average over the full benchmark run (saliency optimization + SAM ViT-H per prompt).}
\label{tab:s_time}
\begin{tabular}{@{}lccc@{}}
\toprule
Model & ms / image & ms / image--prompt & peak GPU (GB) \\
\midrule
\rowcolor{oursbg}\method (gate) & 24 & 10 & 2.3 \\
\msam & 231 & 96 & 4.2 \\
CLIPSeg & 38 & 16 & 0.9 \\
MedCLIP-SAMv2 & $\approx$2{,}200 & -- & -- \\
\bottomrule
\end{tabular}
\end{table}

\section{Release}
\label{sec:s_release}
Upon publication of the paper, we will release code to rebuild \bench from the original public datasets (splits, prompts, absent categories and the body-region rule), the trained gate weights, the evaluation and gating code, and the scripts that produce every number and figure in the paper. We do not redistribute images; each dataset remains under its own license and must be obtained from its source.

\end{document}